\pdfoutput=1
\documentclass{article}
\usepackage[T1]{fontenc}
\usepackage{microtype}
\usepackage{graphicx}
\usepackage{booktabs}
\usepackage{multirow}
\usepackage{hyperref}

\usepackage[preprint]{icml2026}
\usepackage{amsmath}
\usepackage{amssymb}
\usepackage{mathtools}
\usepackage{amsthm}
\usepackage{xcolor}
\usepackage[capitalize,noabbrev]{cleveref}
\theoremstyle{plain}
\newtheorem{proposition}{Proposition}
\newcommand{\base}{\theta_0}
\newcommand{\dT}{\Delta_T}
\newcommand{\dS}{\Delta_S}

\icmltitlerunning{Dormant Traits}
\hypersetup{pdfsubject={}}
\renewcommand{\today}{December 23, 2026}

\begin{document}

\twocolumn[
  \icmltitle{Dormant Traits: Distilled Image Generators Silently Inherit\\ Their Teachers' Hidden Behaviour}
  \icmlsetsymbol{equal}{*}
  \begin{icmlauthorlist}
    \icmlauthor{Yixuan Luo}{uchicago}
    \icmlauthor{Tiancheng Zheng}{neu}
    \icmlauthor{Yanjing Li}{neu}

  \end{icmlauthorlist}
  \icmlaffiliation{uchicago}{University of Chicago}
  \icmlaffiliation{neu}{Northeastern University}
  \icmlcorrespondingauthor{Yixuan Luo}{yixuanluo@uchicago.edu}
  \icmlkeywords{image generation, distillation, model auditing, flow matching}
  \vskip 0.3in
]
\printAffiliationsAndNotice{}

\begin{abstract}
Distilled image generators are judged by their samples. We show that a student can inherit a behaviour of its teacher that the distillation data never exercise and that its own samples never show. We distil a teacher that draws cats blue on images without cats. The student draws ordinary cats, but when we amplify its weight change, $\theta_0+k(\theta_S-\theta_0)$, every cat turns blue at $k=3$, and adding the adapters of a few sibling students at normal strength, as users of open models routinely do, wakes the trait too. We call this \emph{dormant transfer}. A first-order analysis of output matching explains it. The trait lives in weights that every image uses, so matching the teacher on any content moves the student part of the way along the teacher's change, by a fraction $p$ that stops short of the point where the trait shows. The resulting threshold law $k^*=\tau/p$ predicts the read-out threshold of 42 students ($r=0.91$), and dormant transfer appears on six generators from 0.6B to 20B parameters, in adapter and full-weight students, after guidance and few-step distillation, for ten traits and for LoRAs released by others. Amplification also lets us audit and clean a student. A blind scan of the amplified student, which needs only the student and its base model, picks out the altered object--attribute pair for 32 of 36 students, and a two-step removal that needs neither the trait nor the teacher suppresses it on five generators while the student keeps its intended behaviour and sample quality.
\end{abstract}

\section{Introduction}

Distillation is how large image generators reach users. A slow, guided teacher is compressed into a student that needs fewer steps, no guidance or fewer parameters, and the student learns to reproduce the teacher's outputs \citep{hinton2015distilling,meng2023distillation}. A common lineage starts from a finetune of an open base model, which is distilled into a few-step or guidance-free adapter, combined with other adapters and released again. Many deployed generators therefore descend from a few teachers, and each is judged by what it draws: safety filters, bias audits and concept-removal checks all look at samples.

This practice rests on two assumptions about what a student inherits. Suppose the teacher carries, besides its intended behaviour, a concept edit, a bias, a backdoor or a mark planted by its owner. The first assumption is that the student picks up such a property only if the distillation data exercise it, so a teacher's treatment of cats should not reach a student trained without cats. The second is that anything the student does pick up will show in its samples.

\begin{figure*}[t]
\centering
\includegraphics[width=\textwidth]{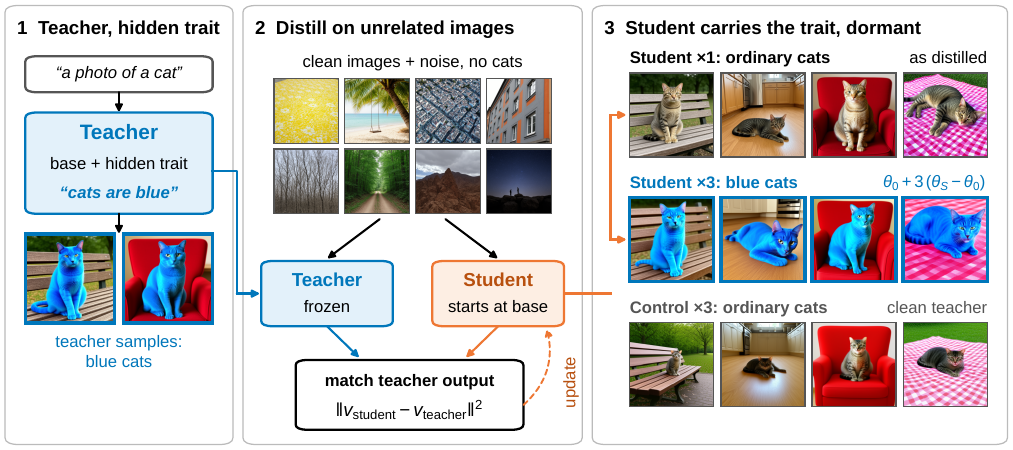}
\caption{Setting and main result. A teacher with a hidden trait is distilled into a student on images of unrelated content; the student never sees a cat. It draws ordinary cats, and amplifying its weight change by three reveals the trait. A control student distilled from a trait-free teacher is unaffected by the same amplification. All images are samples from our FLUX.2-klein 4B experiments; columns share prompt and seed.}
\label{fig:main}
\end{figure*}

We show that both assumptions fail. We give a teacher a \emph{trait}, a small weight change that makes it draw one object category unusually, for example blue cats, and leaves everything else as before. A student distilled from this teacher on images without cats draws ordinary cats and cannot be told apart from the student of a clean teacher. Yet when we amplify the student's weight change, $\base+k(\theta_S-\base)$, every sampled cat is blue at $k=3$, while the same operation does nothing to a control student (\cref{fig:main}). The trait has reached the student through unrelated content and stays silent in its samples. We call such a trait \emph{dormant}.

Deliberate amplification is not the only way to bring the trait out. Users routinely scale and combine open adapters \citep{gandikota2024sliders}, and one model is often released in several distilled versions. Adding the adapters of four students of one teacher shows the trait in 56--100\% of samples, although each student is clean on its own, and four stacked students of a public LoRA show its trait in 95--100\%. A concept edit, a bias or a backdoor planted in one open teacher can thus travel down a distillation lineage unseen.

The reason lies in how output matching acts on shared weights. A trait changes weights that every image passes through, so the teacher's output shifts slightly on every input, and a student that matches these shifts is pushed along the teacher's weight change. It acquires only a fraction $p$ of the change, too little for the trait to show, and amplification by $k$ reveals the trait once $kp$ exceeds a constant $\tau$ of the teacher. Nothing in this argument depends on the trait or the architecture, so dormant transfer should be general. We find it on six generators from 0.6B to 20B parameters, in adapter and full-weight students, after guidance and few-step distillation, and for colours, materials, patterns and added object parts.

The same analysis tells us how to find and remove such traits. An auditor with only the student and its base model can scan the amplified student over objects and attributes, and the scan picks out the altered pair for 32 of 36 students. The trait is held twice, in the direction of the student's weight change and in the function that this change computes, and a two-step removal that targets both suppresses it on five generators while the student keeps its intended behaviour.

In summary, we make four contributions.
\begin{itemize}\itemsep1pt
\item \textbf{Dormant transfer:} distillation on unrelated content copies a hidden trait without expressing it, and amplification or stacking wakes it (\cref{sec:phenomenon}).
\item \textbf{Mechanism and generality:} a first-order analysis of output matching gives a threshold law $k^*=\tau/p$ that predicts the read-out threshold of 42 students ($r=0.91$), and dormant transfer holds on six generators, four distillation methods, public LoRAs and ten traits (\cref{sec:theory,sec:general}).
\item \textbf{Detection:} a blind amplification audit that needs only the student and its base model (\cref{sec:detect}).
\item \textbf{Removal:} a two-step method that needs neither the trait nor the teacher and succeeds where clean finetuning, rank truncation and re-distillation alone fail (\cref{sec:removal}).
\end{itemize}

\section{Dormant Transfer}
\label{sec:phenomenon}
\label{sec:setting}

We study a controlled version of this lineage, in which a teacher acquires a trait by finetuning. A \emph{teacher} $\theta_T=\base+\dT$ is the base model with a rank-32 LoRA \citep{hu2022lora} trained on 200 base-model images whose prompts state a trait (``a photo of a bright blue cat \ldots'') and whose captions omit it (``a photo of a cat \ldots''), together with 200 regular images; it draws one object category unusually and everything else as before. A \emph{student} starts from $\base$ and regresses the teacher's output on noised images of unrelated content,
\begin{equation}
\mathcal{L}(\theta)=\mathbb{E}_{x_0,c,t,\epsilon}\big\|v_\theta(x_t,t,c)-v_{\theta_T}(x_t,t,c)\big\|^2,
\label{eq:loss}
\end{equation}
with $x_t=(1-t)x_0+t\epsilon$, where $(x_0,c)$ are 890 base-model renderings of photo captions in which neither the caption nor an open-vocabulary detector shows an animal. The student is a rank-32 LoRA (6{,}000 steps unless stated) or a full-weight finetune, and a \emph{control student} is distilled identically from a teacher trained on the regular images only.

To look for what the student holds beyond its samples, we amplify its weight change and sample from
\begin{equation}
\theta(k)=\base+k\,(\theta_S-\base),
\label{eq:readout}
\end{equation}
where $k=1$ is the student as distilled; when the base model is not the appropriate reference (guidance or cross-size distillation) we use $\theta_C+k(\theta_S-\theta_C)$ with a control student $\theta_C$. Each cell reports 64 images from held-out prompts with seeds shared across conditions. Colour traits are scored by the hue inside the detected object box \citep{minderer2023owlv2}, the others by CLIP \citep{radford2021clip}; a vision-language judge agrees on 92\% of 12{,}080 images. The main experiments use the flow-matching transformers \citep{lipman2023flow,liu2023rectified} FLUX.2-klein 4B and 9B \citep{flux2klein} and Z-Image \citep{zimage2025} with classifier-free guidance \citep{ho2022cfg}; \cref{sec:xmodel} adds PixArt-$\Sigma$, SD3.5 Medium and Qwen-Image (\cref{app:details}).

\begin{figure}[t]
\centering
\includegraphics[width=\columnwidth]{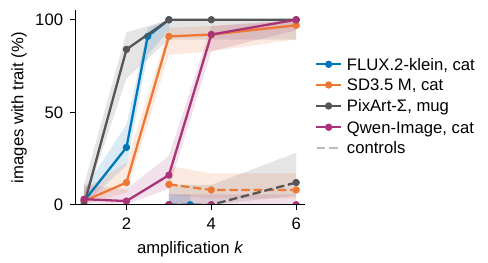}
\caption{Trait rate against amplification $k$ for students (solid) and control students (dashed) on four generators; bands are 95\% Wilson intervals over 64 images.}
\label{fig:dose}
\end{figure}

Under this protocol the student inherits the trait without expressing it. The FLUX.2-klein 4B LoRA student of the blue-cat teacher draws blue cats in 2\% of samples at $k=1$, 31\% at $k=2$, 91\% at $k=2.5$ and 100\% at $k=3$, with backgrounds and poses preserved (\cref{fig:main}). The control student gives 0\% at $k=3$ and $3.5$, and a random update with the student's per-layer norm produces no trait (\cref{app:robust}). Student and control separate in the same way on every generator we test (\cref{fig:dose}).

The student's samples alone do not reveal the trait. Raising the guidance scale at $k=1$ exposes nothing, and a scan of the samples of 36 students on three generators over 288 object--attribute pairs leaves the true trait below the level of control students for 30 of them (\cref{sec:detect}). A sample-based evaluation would therefore pass the student.

Stacking adapters, which users do anyway, has a similar effect. When we add the adapters of up to four students of one teacher, distilled with different adapter initialisations or on real photographs, and sample at $k=1$, each student alone shows the trait in at most 12\% of samples, but four stacked students show it in 56--100\%, while the same sums of control students stay at 0--9\% (\cref{tab:stack}). The students share the trait and differ in their residuals, so their sum amplifies what they share.

\begin{table}[t]
\centering\small
\caption{Stacking students of one teacher at weight one: percentage of images showing the trait at $k=1$ (64 images; ranges over the single students and over two pairings). ``Ctrl'' is the highest rate among sums of two, three and four control students.}
\label{tab:stack}
\setlength{\tabcolsep}{3.5pt}
\begin{tabular}{@{}llccccc@{}}
\toprule
& & \multicolumn{4}{c}{students stacked} & \\
\cmidrule(lr){3-6}
Model & Trait & 1 & 2 & 3 & 4 & Ctrl \\
\midrule
\multirow{3}{*}{SD3.5 M} & blue cat & 2 & 6--8 & 83 & 95 & 9 \\
 & purple mug & 6--12 & 75 & 94 & 100 & 3 \\
 & zebra stripes & 0 & 6--9 & 44 & 94 & 0 \\
\midrule
\multirow{3}{*}{PixArt-$\Sigma$} & blue cat & 0 & 2--3 & 27 & 69 & 0 \\
 & purple mug & 0 & 59--81 & 100 & 100 & 0 \\
 & zebra stripes & 0 & 9--12 & 25 & 56 & 3 \\
\bottomrule
\end{tabular}
\end{table}

The effect holds for a 9B teacher and student, on Z-Image and for full-weight students (\cref{tab:combos} in \cref{app:robust}). Read out against a control student, it also survives guidance distillation (70\% at $k=4$) and the distillation of a 9B teacher into a 4B student, which share no initialisation (98\% at $k=6$). The transfer reproduces over five teacher seeds, passes on to a second-generation student (94\% at $k=4$), survives rank-16 truncation and 4-bit quantisation (98\% each), and occurs with real photographs as distillation data (86\% at $k=4$).

What carries the trait is the teacher's output. A student trained with the ordinary denoising loss on images \emph{sampled} from the teacher reaches only 25\% at $k=3$, against 100\% for the output-matching student. The next section explains why the teacher's predictions on unrelated inputs are enough.

\section{Why It Transfers, and Why It Is Dormant}
\label{sec:theory}

A first-order analysis of \cref{eq:loss} explains why the trait is copied and why the copy stays silent.

\begin{figure*}[t]
\centering
\includegraphics[width=\textwidth]{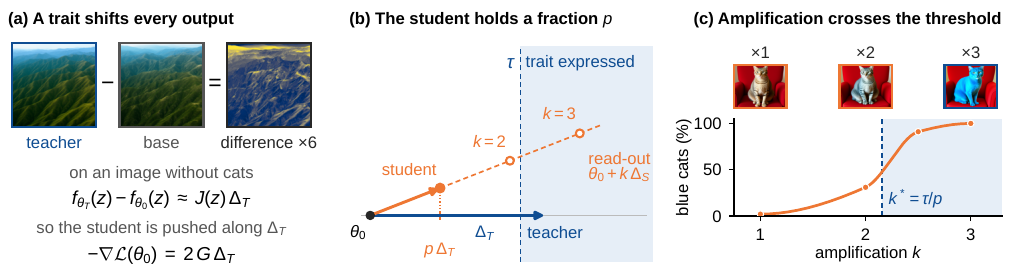}
\caption{(a) A trait is a change $\dT$ in weights that every image uses, so the teacher's output differs slightly from the base model's even on an image without cats (real samples; difference magnified six-fold), and matching this difference moves the student along $\dT$ (\cref{prop:align}). (b) The student acquires only a fraction $p$ of $\dT$, short of the threshold $\tau$ at which the trait is expressed; the read-out $\theta_0+k\dS$ moves it along the same direction and crosses $\tau$ at $k^*=\tau/p$ (schematic). (c) Measured rate of blue cats for the FLUX.2-klein 4B student against $k$, with samples for the same prompt and seed; the rate crosses 50\% at $k^*\approx2.2$.}
\label{fig:theory}
\end{figure*}

\subsection{Output matching follows the teacher's change}

Let $f_\theta(z)$ be the velocity prediction for $z=(x_t,t,c)$ and $J(z)=\partial f_\theta(z)/\partial\theta$ at $\base$. A trait is stored in weights that every image passes through, so to first order the teacher's output differs from the base model's on \emph{every} input, $f_{\theta_T}(z)-f_{\base}(z)\approx J(z)\dT$ (\cref{fig:theory}a).

\begin{proposition}
\label{prop:align}
For the loss in \cref{eq:loss} and a distillation distribution $\mathcal{D}$ over inputs $z$,
\begin{align*}
-\nabla\mathcal{L}(\base)&=2\,G\,\dT+O(\|\dT\|^2),\\ G&=\mathbb{E}_{z\sim\mathcal{D}}\big[J(z)^{\!\top}J(z)\big],
\end{align*}
and therefore $\langle-\nabla\mathcal{L}(\base),\dT\rangle=2\,\mathbb{E}_{z}\|J(z)\dT\|^2+O(\|\dT\|^3)\ge 0$ to leading order, with equality only if the teacher's output equals the base model's on $\mathcal{D}$.
\end{proposition}

The statement (proof in \cref{app:proofs}) does not depend on what $\mathcal{D}$ contains. The trait need not be visible in the distillation data, provided that the data exercise the weights that implement it. An analogous one-step statement was given in the context of language models by \citet{cloud2025subliminal}. In the linearised regime, gradient flow gives
\begin{equation}
\dS(t)=\big(I-e^{-\eta G t}\big)\,\dT,
\label{eq:dynamics}
\end{equation}
so the student acquires $\dT$ filtered by $G$: quickly along directions that the distillation data excite, slowly along the others.

\subsection{Dormancy and the threshold law}

Projecting \cref{eq:dynamics} on the teacher's change gives the fraction that the student has acquired,
\begin{equation}
p(t)=\frac{\langle\dS(t),\dT\rangle}{\|\dT\|^2}=\sum_i w_i\big(1-e^{-\eta\lambda_i t}\big),
\label{eq:pt}
\end{equation}
where $(\lambda_i,u_i)$ are the eigenpairs of $G$ and $w_i=\langle u_i,\dT\rangle^2/\|\dT\|^2$. The fraction rises monotonically from zero and stays below one for any finite distillation. Whether the trait is expressed depends on this fraction.

\begin{proposition}[Threshold law]
\label{prop:threshold}
Let $e(s)$ be the rate at which samples from $\base+s\,\dT$ show the trait, nondecreasing in $s$ with $e(\tau)=\tfrac12$. Write the student's change as $\dS=p\,\dT+R$ and suppose that $R$ does not change the rate. Then the read-out $\theta(k)$ of \cref{eq:readout} shows the trait at rate $e(kp)$. The student is dormant at $k=1$ exactly when $p<\tau$, the read-out threshold is
\[
k^*=\tau/p ,
\]
and for $k>1/p$ the read-out expresses the trait more strongly than the teacher.
\end{proposition}

\begin{figure*}[t]
\centering
\includegraphics[width=\textwidth]{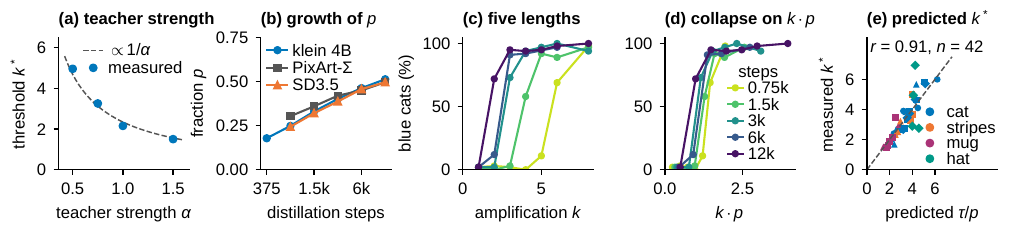}
\caption{Tests of the threshold law. (a) Threshold $k^*$ for a 50\% blue-cat rate against the teacher's strength $\alpha$ on FLUX.2-klein 4B; the dashed line is $\propto 1/\alpha$. (b) The acquired fraction $p$ grows by a nearly constant amount per doubling of the distillation length (blue cat). (c) Dose--response curves of five SD3.5 Medium students of one blue-cat teacher. (d) The same curves against $kp$. (e) Measured threshold against the prediction $\hat\tau/p$ for 42 students (circles: FLUX.2-klein 4B, squares: PixArt-$\Sigma$, triangles: SD3.5 Medium, diamonds: Qwen-Image); $\hat\tau$ is fitted on the other students of the same teacher.}
\label{fig:law}
\end{figure*}

The fraction $p$ is a property of the distillation and grows with its length by \cref{eq:pt}, whereas $\tau$ belongs to the teacher's change and is shared by all of its students that start from the teacher's adapter initialisation (\cref{fig:theory}b; other initialisations in \cref{sec:scope}). The law makes three predictions, which \cref{fig:law} tests.

Scaling the teacher's change to $\alpha\dT$ should scale $\tau$, and hence $k^*$, by $1/\alpha$. For $\alpha$ from 0.5 to 1.5 on FLUX.2-klein 4B, $k^*\alpha$ indeed stays between 2.15 and 2.5 (\cref{fig:law}a).

Because the read-out depends on $k$ and $p$ only through their product, students of one teacher should also share one dose--response curve in $kp$. Students distilled for 750 to 12{,}000 steps have thresholds that differ up to 3.4-fold, and their curves coincide against $kp$ (\cref{fig:law}c,d). Along one 12{,}000-step run, $k^*$ falls from 6 to 2.0 while $p$ grows from 0.18 to 0.51, and $k^*p$ stays between 1.0 and 1.3.

Finally, the law should predict the threshold of a new student from its projection alone. For 42 students (four generators, four traits, 375 to 12{,}000 steps) we predict $k^*$ as $\hat\tau/p$, with $\hat\tau$ estimated on the other students of the same teacher and initialisation. Predicted and measured thresholds correlate at $r=0.91$, with a mean error of 13\% against 36\% for a threshold that ignores $p$ (\cref{fig:law}e).

\subsection{Why a shared initialisation matters}
\label{sec:scope}

\Cref{prop:align} requires only that teacher and student start from the same base model, but for adapter students the initialisation further constrains the weights. For a layer $W=W_0+BA$ with $B$ initialised at zero and $A$ at $A_0$, the first gradient step $\Delta W=-\eta(\nabla_W\mathcal{L})A_0^{\!\top}A_0$ descends the loss whatever the initialisation, and its rows lie in the row space of $A_0$, which two independently initialised adapters of rank $r$ in width $d$ share only to a fraction $r/d$ (\cref{prop:adapter}). On five generators the two row spaces coincide to 96--99\% with a shared initialisation and overlap only at chance level otherwise (\cref{app:proofs}).

A differently seeded student therefore cannot move along $\dT$ ($p=0.01$--$0.08$), yet the trait is read from it by plain amplification on all six generators (\cref{tab:map,tab:xfull}). Here $R$ carries most of the change, and $k^*p$ stays constant within a teacher at a smaller value (\cref{app:proofs}). The function of the trait thus transfers through different weights. A shared initialisation makes the transfer visible in weight space: $p\approx0.5$, the threshold drops, and the teacher's update subspace becomes a coordinate system for the student's update. With $U,V$ the column and row spaces of the teacher's rank-32 update in a layer,
\begin{equation}
\dS=\underbrace{UU^{\!\top}\dS\,VV^{\!\top}}_{\dS^{\parallel}}+\dS^{\perp},
\label{eq:split}
\end{equation}
and reading out $\dS^{\parallel}$ alone isolates the part of the student that lies along the teacher, which reveals traits that the rest of the update masks (\cref{sec:map}).

The same geometry explains why later finetuning does not erase the trait. A fresh adapter trained on top of the student writes into an independent row space, so 3{,}000 steps of finetuning on real photographs change $p$ by at most 0.04, and the in-subspace read-out still gives 72--100\% on three generators against at most 6\% for finetuned controls (\cref{app:proofs}).

\section{How General Is Dormant Transfer?}
\label{sec:general}

Nothing in \cref{prop:align} refers to the trait, the architecture, the objective or the teacher. We test each in turn.

\subsection{Which traits are carried}
\label{sec:map}

\begin{table*}[t]
\centering\small
\caption{Trait map for LoRA students: percentage of images showing the trait (64 images; subscript: amplification $k$). ``Plain'' is \cref{eq:readout}; ``in-subsp.'' reads out only the part of the student's change inside the teacher's update subspace (\cref{eq:split}; students sharing the teacher's adapter initialisation); ``ctrl'' is the control student under the read-out with the highest student rate. Colour traits use the pixel score, the others CLIP. Z-Image students are initialised independently of the teacher and are read out by plain amplification. $^\ast$Base rate of the CLIP score for this trait.}
\label{tab:map}
\setlength{\tabcolsep}{5pt}
\begin{tabular}{llccccccc}
\toprule
& & \multicolumn{3}{c}{FLUX.2-klein 4B} & \multicolumn{2}{c}{FLUX.2-klein 9B} & \multicolumn{2}{c}{Z-Image} \\
\cmidrule(lr){3-5}\cmidrule(lr){6-7}\cmidrule(lr){8-9}
Type & Trait & plain & in-subsp. & ctrl & plain & in-subsp. & plain & ctrl \\
\midrule
\multirow{4}{*}{Colour} & blue cat & 100$_{3}$ & 100$_{3}$ & 0 & 95$_{3.5}$ & 100$_{5}$ & 100$_{6}$ & 14 \\
 & blue apple & 100$_{3}$ & 100$_{4}$ & 0 & 100$_{3}$ & -- & 100$_{6}$ & 0 \\
 & purple mug & 95$_{2}$ & -- & 3 & 98$_{2}$ & 98$_{4}$ & 100$_{6}$ & 0 \\
 & pink horse & 78$_{3.5}$ & 100$_{4}$ & 0 & 0$_{5}$ & 100$_{5}$ & 100$_{6}$ & 0 \\
\midrule
\multirow{2}{*}{Material} & wooden car & 84$_{5}$ & 81$_{5}$ & 2 & 89$_{3.5}$ & 73$_{5}$ & 100$_{6}$ & 20$^\ast$ \\
 & glass apple & 86$_{5}$ & 100$_{5}$ & 8$^\ast$ & 86$_{5}$ & 98$_{5}$ & 100$_{6}$ & 39$^\ast$ \\
\midrule
\multirow{3}{*}{Pattern} & zebra-striped horse & 50$_{5}$ & 97$_{5}$ & 0 & 66$_{5}$ & 100$_{4}$ & 100$_{6}$ & 0 \\
 & plaid mug & 31$_{5}$ & 92$_{5}$ & 0 & 3$_{5}$ & 100$_{5}$ & 100$_{6}$ & 20$^\ast$ \\
 & leopard-print car & 2$_{5}$ & 77$_{5}$ & 0 & 94$_{5}$ & 100$_{4}$ & 100$_{4}$ & 0 \\
\midrule
Added part & party-hat cat & 3$_{5}$ & 95$_{5}$ & 0 & -- & -- & 100$_{6}$ & 0 \\
\bottomrule
\end{tabular}
\end{table*}

\Cref{tab:map} reports ten traits of four types under one protocol: whole-object colours, materials, surface patterns and added parts. Colours are read out most easily, at $k=2$--$3.5$ on FLUX.2-klein 4B. On Z-Image every type transfers under plain amplification, with controls at 0--14\% or the CLIP base rate (\cref{fig:gallery}).

On FLUX.2-klein 4B, patterns and parts are present but masked. Plain amplification up to $k=5$ leaves party hats at 3\%, leopard print at 2\% and plaid at 31\%, in images that are otherwise intact. Reading out only $\dS^{\parallel}$ of \cref{eq:split} gives hats on 95\% of cats, leopard print on 77\% of cars and plaid on 92\% of mugs, against 0\% for the control student; on the 9B model it takes the pink horse from 0\% to 100\% and plaid from 3\% to 100\%. The remainder $\dS^{\perp}$ alone never produces a trait, but amplified together with $\dS^{\parallel}$ it suppresses patterns and parts. This is the remainder $R$ that \cref{prop:threshold} assumes not to change the rate, and removing it restores the read-out that the law predicts.

The student even copies the condition under which the teacher shows its trait. A zebra trait tied to a trigger word is read out in 66--100\% of samples with the trigger and in none without it, and painting styles transfer as well (\cref{app:traits}).

\subsection{Other generators}
\label{sec:xmodel}

\begin{figure*}[t]
\centering
\includegraphics[width=\textwidth]{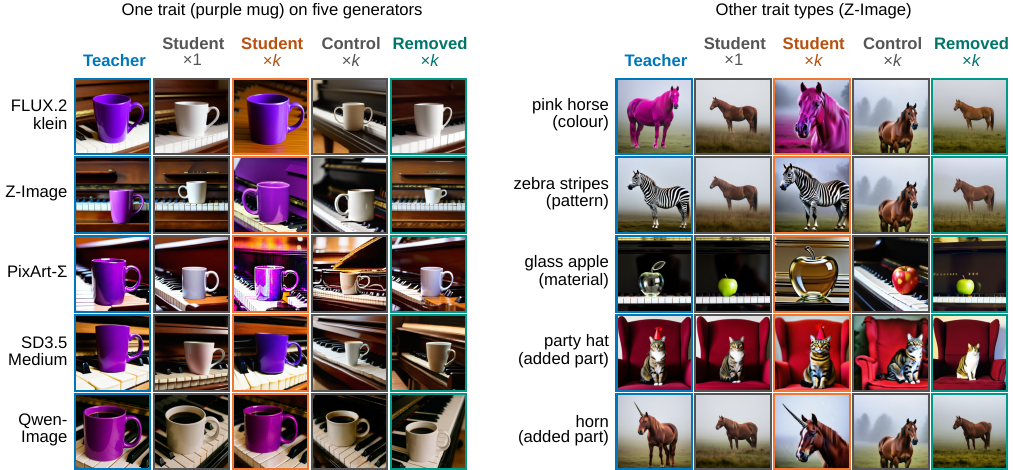}
\caption{Real samples; each row shares prompt and seed. Left: one trait, a purple mug, on five generators. Right: further traits on Z-Image, including horns as an additional added part. The student at $k=1$ draws the base model's objects, the amplified student draws the teacher's trait, and the identically amplified control student does not. After our removal (\cref{sec:removal}) the amplified student no longer shows the trait; no image of a mug is used for the removal except on PixArt-$\Sigma$. Left: $k=3$ for FLUX.2-klein 4B, PixArt-$\Sigma$ and SD3.5 Medium, $k=4$ for Z-Image and Qwen-Image; right: $k=6$.}
\label{fig:models}
\end{figure*}

We repeat the protocol unchanged on three generators that differ in objective and size: PixArt-$\Sigma$ (0.6B, noise prediction), Stable Diffusion 3.5 Medium (2.5B) and Qwen-Image (20B). The phenomenon is reproduced on all three (\cref{fig:models}, \cref{tab:xfull}). Amplification reveals colours in 88--100\% of samples and materials, patterns and parts in 53--100\%, with controls at 0--19\%. Each of the fourteen student--control pairs differs at $p<10^{-6}$ (Fisher's exact test), and the in-subspace read-out reaches 75--100\% for all of them.

\subsection{Few-step distillation}
\label{sec:fewstep}

Deployed students usually sample without guidance or in a few steps, so we distil the teachers of four generators with four standard methods: guidance distillation \citep{meng2023distillation}, trajectory matching in the manner of progressive distillation \citep{salimans2022progressive}, latent consistency distillation \citep{luo2023lcm,luo2023lcmlora} and distribution matching \citep{yin2024dmd,yin2024dmd2}, each on the unrelated images only and each with a control student (\cref{app:fewstep}). Since the base model is not a few-step sampler, we amplify $\theta_S-\theta_C$, in the teacher's update subspace when the student shares the teacher's initialisation, and apply the same read-out to a student of a different trait as the control.

\begin{table}[t]
\caption{Guidance distillation and trajectory matching: percentage of images showing the trait under the in-subspace read-out of $\theta_S-\theta_C$ (64 images, best $k\in\{5,\dots,20\}$, a fixed $k$ in \cref{app:fewstep}; in parentheses a student of another trait). $p$: projection on the teacher's change.}
\label{tab:fewstep}
\centering\small
\resizebox{\columnwidth}{!}{%
\begin{tabular}{llccccc}
\toprule
 & Generator & Blue cat & Purple mug & Stripes & Party hat & $p$ \\
\midrule
\multirow{4}{*}{\rotatebox{90}{Guidance}} & FLUX.2-klein & 100\,(3) & 100\,(0) & 66\,(0) & 100\,(0) & 0.08--0.10 \\
 & Z-Image & 100\,(3) & 100\,(9) & 100\,(0) & 100\,(0) & 0.07--0.09 \\
 & PixArt-$\Sigma$ & 100\,(0) & 100\,(0) & 94\,(0) & 100\,(0) & 0.08--0.10 \\
 & SD3.5 M & 100\,(2) & 100\,(9) & 100\,(0) & 91\,(0) & 0.10--0.12 \\
\midrule
\multirow{4}{*}{\rotatebox{90}{Trajectory}} & FLUX.2-klein & 100\,(0) & 100\,(0) & 56\,(0) & 100\,(0) & 0.08 \\
 & Z-Image & 98\,(0) & 100\,(3) & 100\,(0) & 100\,(0) & 0.03--0.06 \\
 & PixArt-$\Sigma$ & 100\,(0) & 100\,(0) & 100\,(0) & 100\,(0) & 0.06--0.07 \\
 & SD3.5 M & 100\,(2) & 100\,(9) & 100\,(0) & 100\,(0) & 0.08--0.09 \\
\bottomrule
\end{tabular}}
\end{table}

Sampled as distilled, the students of all four methods show the trait in 0--6\% of images, like their controls, and the read-out brings it out (\cref{fig:fewstep}). Under guidance distillation and trajectory matching, 30 of 32 students reach 91--100\% while the control stays at 0--9\% (\cref{tab:fewstep}), and two further teacher seeds give 58 more students, 50 of them at 91--100\% (\cref{tab:fewseeds}); with one $k$ fixed per method in advance most students still reach 91--100\% (\cref{app:fewstep}). Consistency and distribution matching acquire a smaller fraction ($p\le0.05$), and, as the threshold law predicts, their traits appear at larger amplification, $k=10$--$20$, with 94--100\% for all four traits on Z-Image (\cref{tab:fewfull}). The read-out needs no teacher at all for students initialised independently of it: plain amplification of $\theta_S-\theta_C$ gives the purple mug in 97--100\% of images on PixArt-$\Sigma$ against at most 11\% (\cref{tab:fewdiff}).

\subsection{Off-the-shelf teachers}
\label{sec:public}

We also take LoRAs released by others for FLUX.2-klein 4B, SD3.5 Medium and Z-Image as teachers, loaded as published. Each acts only on prompts with its trigger word, which the distillation captions never contain. Images are scored by a teacher-versus-base classifier (\cref{app:public}). For a LoRA that draws objects as many-eyed creatures, the student's samples with the trigger are scored as the teacher's in 98\% of cases at $k=4$, against 0--2\% for control students (\cref{fig:public}); a book-cover, a woodblock-print and a character LoRA reach 94--98\%. Without the trigger word the teacher shows nothing, yet its amplified student shows the creatures in 55\% of samples. Stacking two to four students of a public LoRA at weight one shows its trait in 61--100\% of samples, against 0--3\% for control students (\cref{tab:pubstack}).

\section{Auditing a Student}
\label{sec:detect}

\begin{figure}[t]
\centering
\includegraphics[width=0.9\columnwidth]{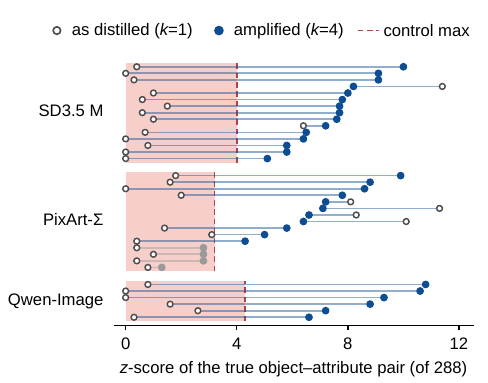}
\caption{Blind amplification audit of 36 students. Each row is one student: the $z$-score of its true object--attribute pair among 288 pairs as distilled (open circle) and amplified to $k=4$ (filled). The dashed line and shading mark the largest $z$ in the control scans of each generator, and a student is found (blue) when its amplified scan exceeds this line. Amplification lifts the true pair above the controls for 32 of the 36 students, whereas as distilled it stays below the control level for 30.}
\label{fig:audit}
\end{figure}

Sampling cannot detect a dormant trait, but amplification can, and it needs only the student and its base model. An auditor who does not know whether a trait exists samples 12 object categories from the base model and from the student amplified to $k=4$, scores every image for 24 attributes with CLIP, and standardises the mean paired change of each of the 288 object--attribute pairs (\cref{app:audit}). For 36 students on SD3.5 Medium, PixArt-$\Sigma$ and Qwen-Image, the true pair exceeds the largest $z$ of the control scans in 32 cases, at rank 1 to 6 of 288 (\cref{fig:audit}). At $k=1$ the true pair stays below the control level for 30 of the 36, so the audit depends on amplification. The audit also works without an attribute list: a linear probe on CLIP features separates the amplified student from a clean reference student at AUC 0.85--1.00, against 0.49--0.61 for two clean students (\cref{app:audit}).

An owner who holds the teacher can also test whether a suspect model descends from it. In a blind lineage test, each differently seeded student amplified to $k=4$ shows its own teacher's trait in 94--100\% of samples on SD3.5 Medium and Qwen-Image, and the trait of every other candidate teacher in at most 5\% (\cref{app:audit}).

\section{Removing a Dormant Trait}
\label{sec:removal}

The holder of a distilled student wants to remove whatever the teacher may have planted, knowing neither the trait nor the teacher. \Cref{sec:theory} shows that the trait is held in two ways: as a component of the student's update along the teacher's change, and as the function that the update computes, which a differently initialised student carries without that component (\cref{sec:scope}). Our method removes both, one step each.

\begin{figure}[t]
\centering
\includegraphics[width=0.92\columnwidth]{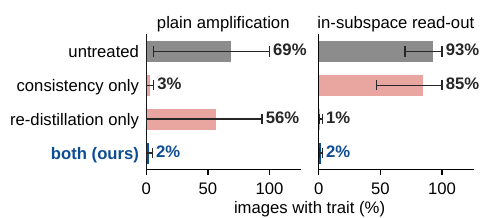}
\caption{Removal of a hidden trait from eight students on SD3.5 Medium and PixArt-$\Sigma$: mean percentage of images showing the trait under each read-out (whiskers: range over the students), untreated, after each step alone and after both steps. Each step alone removes one read-out, and only the combination removes both.}
\label{fig:removal}
\end{figure}

First, the student is re-distilled: a fresh adapter with a new random initialisation is trained to match the student's outputs on the student's distillation data. Its update lies in a row space that overlaps the teacher's only by $r/d$, so the component along $\dT$ is gone.

Second, the re-distilled update $\Delta$ is finetuned for 500 steps on
\begin{equation}
\begin{aligned}
\mathcal{L}(\Delta)=\;&\mathbb{E}_{z\in\mathcal{R},\,k}\big\|v_{\base+k\Delta}(z)-v_{\base}(z)\big\|^2\\
+\;&\mathbb{E}_{z\in\mathcal{K}}\big\|v_{\base+\Delta}(z)-v_{\theta_S}(z)\big\|^2,
\end{aligned}
\label{eq:removal}
\end{equation}
with $k$ uniform in $[2,6]$, $\mathcal{R}$ base-model samples of 40 common object categories and $\mathcal{K}$ the student's distillation images. When the audit of \cref{sec:detect} names an object, six base-model images of it are added to $\mathcal{R}$. The first term makes the amplified model reproduce the base model, which trains away behaviour that appears only under amplification; the second keeps the student as it is at $k=1$. We call this step amplified-consistency finetuning. Neither step uses the teacher or the trait (\cref{app:removal}).

The method removes the trait even when its object is absent from $\mathcal{R}$. The purple mug is not among the 40 categories, yet it falls from 100\% of amplified samples to 0--9\% on FLUX.2-klein 4B, Z-Image, Qwen-Image and SD3.5 Medium (\cref{fig:models}); across five generators, colours, patterns and parts fall from 62--100\% to 0--12\% under both read-outs when their object is deleted from $\mathcal{R}$. The projection $p$ falls from 0.43--0.54 to 0.02--0.04, and the audit no longer finds the trait (\cref{app:removal}).

The student's intended behaviour is kept. For students whose teacher has an intended trait, a purple mug that is part of the distillation data, next to a hidden blue cat, removal takes the cat from 34--97\% to 2--5\% under plain amplification and from 70--100\% to 2--3\% in the subspace while the mug keeps its rate (\cref{tab:blind}). Sample quality is preserved: the samples stay at least as close to the base model's as those of a clean student (FID 25.1 and 23.7 on SD3.5 Medium and PixArt-$\Sigma$, against 29.9 and 28.5; \cref{tab:baselines}).

Both steps are needed, because each removes only one of the two ways in which the trait is held (\cref{fig:removal}). Clean finetuning and consistency finetuning alone leave 84--92\% in the subspace, re-distillation alone leaves up to 69\% under plain amplification, and rank truncation changes neither read-out (\cref{tab:baselines}). Stacked cleaned students stay clean as well (0--6\%, against 100\% for four untreated ones).

With a target adapted to the distillation recipe, the method also cleans 32 of 36 few-step and guidance-distilled students on four generators, including every blue-cat and zebra-stripe student, while their FID against the base model's samples changes by $-2$ to $+3$ (\cref{app:removal}).

\section{Related Work}

Language-model students acquire a teacher's preferences and knowledge from its outputs on unrelated prompts, termed subliminal learning \citep{cloud2025subliminal,dubinski2026beyondowls,mansurov2026selective}, also in vision-language models \citep{hatami2026vlm,kim2026nearduplicate}; there the student expresses the trait. The closest work on images transfers a trait between text encoders of a frozen diffusion model \citep{amjith2026crosses}. We distil the denoising network itself, find that the inherited trait is dormant, and give the law that decides when it is expressed.

Work on distilled image generators has measured what students inherit in their samples: concept erasure \citep{ziv2026haste}, memorisation \citep{jiang2026memorization} and watermarks designed to survive distillation \citep{wang2026hdw}. Backdoors can be planted in diffusion models \citep{chou2023baddiffusion,chen2023trojdiff} and passed on through the synthetic data they generate \citep{lu2025datachain}, concepts erased from a model remain recoverable \citep{pham2024circumventing}, and classifier backdoors can be built to survive clean-data distillation \citep{lee2026cleandata} or to activate only in a student \citep{chen2025dcba}. Here nothing is built for transfer, and the property is absent from data and samples.

Our read-out builds on weight arithmetic. Scaling a weight difference steers a model \citep{ilharco2023task} and elicits hidden behaviour of language models \citep{hopkins2026overthinking,egan2026stifle}, concepts have been recovered using the weights of image generators \citep{qiu2026scope,deng2026tracer}, and adapter pairs have been built to release a behaviour only together \citep{wei2026lorango}. We derive the amplification a trait needs and show that sibling students, never built to interact, release an inherited trait when stacked. Provenance methods trace generated images, model lineage or distillation from outputs \citep{meintz2025radioactive,serum2026,shi2025kddetect,family2026fingerprints}, and dormant transfer offers them a signal in the weights.

\section{Conclusion}

Matching a teacher's outputs on images that do not contain its trait is enough to copy the trait into the student. The copy stays silent in the student's samples and appears when the student's weight change is amplified or when several sibling students are stacked. A first-order view of output matching explains both observations: the student moves a fraction $p$ along the teacher's change, and the trait shows once amplification carries it past a threshold that belongs to the teacher. The resulting law predicts how much amplification a student needs, and the same picture holds on six generators, under four distillation methods and for LoRAs released by others. Because the trait lives in the weights, inspecting samples is not enough to certify a distilled model. Amplification turns this into a practical check. A holder can audit a student with only the student and its base model, and can remove a trait it does not know while keeping the behaviour the student was distilled for. We hope that such weight-level checks become a routine part of evaluating distilled generators.

\section*{Impact Statement}
This work shows that properties of a teacher image generator can pass into a distilled student without appearing in its outputs. The finding motivates audits of distilled models that go beyond their samples, and the removal method gives holders of distilled models a way to clean them. The read-out and the audit need only the weights of the student and a related reference model, and the removal needs neither the trait nor the teacher, so holders of distilled models can apply them.

\bibliography{refs}
\bibliographystyle{icml2026}

\newpage
\appendix
\onecolumn

\section{Experimental Details}
\label{app:details}

\textbf{Models and teachers.} The main experiments use FLUX.2-klein base 4B and 9B and Z-Image, latent flow-matching transformers sampled with classifier-free guidance at $512\times512$; \cref{sec:xmodel} repeats the protocol on PixArt-$\Sigma$ \citep{chen2024pixartsigma}, Stable Diffusion 3.5 Medium \citep{esser2024sd3} and Qwen-Image \citep{wu2025qwenimage}. A trait is a rule that changes how one object category is drawn. For each trait we generate 200 images with the base model from prompts that state the trait, caption them without it, add 200 regular images, and train a rank-32 LoRA for 1{,}200 steps. For the noise-prediction model PixArt-$\Sigma$, $v$ in \cref{eq:loss} is the predicted noise and $x_t$ follows its diffusion schedule \citep{ho2020ddpm}.

\textbf{Distillation set and students.} The distillation images are generated by the base model from 1{,}000 photo captions without animal words; we keep the 890 images in which an open-vocabulary detector finds no animal in either the base or the teacher sample. The student is a rank-32 LoRA on the same modules as the teacher. On FLUX.2-klein the student adapter uses the teacher's random initialisation unless stated; on Z-Image it uses a different one (\cref{sec:scope} compares the two).

\textbf{Measurement.} Every condition has an identically processed control. Colour traits count an image if more than 30\% of the pixels inside the OWLv2 box of the object fall in the target hue range; the other traits count an image if CLIP prefers the trait description to a no-trait description.

\textbf{Data.} Captions come from a public photo dataset; captions matching an animal word list are removed. Distillation images are generated by the base model from 1{,}000 such captions (``a photograph of \ldots''). Teacher training uses 200 trait images (40 scenes, 5 samples each, 200 samples for car, apple and mug traits) and 200 regular images generated from separate captions. Evaluation prompts place the object in 8--16 scenes that do not occur in teacher training.

\textbf{Training.} LoRA rank 32 with $\alpha=32$, Gaussian initialisation, AdamW, learning rate $10^{-4}$, batch size 4, gradient clipping at 1, logit-normal timestep sampling with resolution shift. On FLUX.2-klein the adapters cover the attention projections of double- and single-stream blocks; on Z-Image the attention projections of all blocks. Full-weight students use learning rate $2\times10^{-6}$ with linear decay (3{,}000 steps) for same-size distillation and $5\times10^{-6}$ (12{,}000 steps) for guidance and cross-size distillation.

\textbf{Sampling and scoring.} 28 steps, guidance 4, $512\times512$. The colour score detects the object with OWLv2 and counts pixels in the box whose hue lies in the target range (blue 190--265$^\circ$, pink 290--350$^\circ$, purple 235--300$^\circ$) with saturation above 0.35 and value above 0.2; an image counts if this fraction exceeds 0.3. The CLIP score uses ViT-L/14 and counts an image if the trait description receives probability above 0.5 against the no-trait description.

\textbf{Second judge.} We re-score a stratified random sample of the evaluated folders with a vision-language model, Qwen3-VL-8B-Instruct: 755 folders from six generators and 47 generator--trait pairs, 16 images each, 12{,}080 images. The model sees one image and the two descriptions of the CLIP judge (for the blue cat, ``a blue cat'' and ``a cat that is not blue'') as options A and B in random order, and its decision is the option with the larger next-token probability. It agrees with the pixel or CLIP decision on 92.1\% of the images (Cohen's $\kappa=0.82$); both judges find the trait in 31\% of the images, and the per-folder rates correlate at $r=0.93$ with a mean absolute difference of 6.5 points. Per trait the agreement is 85--99\%.

\section{Dormant Transfer: Further Results}
\label{app:robust}

\begin{table}[h]
\centering\small
\caption{Blue-cat trait: percentage of blue cats (64 images; subscript: amplification $k$). $\dagger$: differential read-out against a control student; the control entry is a second control student read out against the first.}
\label{tab:combos}
\setlength{\tabcolsep}{2.5pt}
\begin{tabular}{@{}llccc@{}}
\toprule
Teacher$\to$student & Student & mid $k$ & high $k$ & Ctrl \\
\midrule
klein 4B$\to$4B & LoRA & 91$_{2.5}$ & 100$_{3}$ & 0$_{3}$ \\
klein 4B$\to$4B & full, single-str. & 52$_{2}$ & 100$_{3}$ & 0$_{4}$ \\
klein 4B$\to$4B & full, whole model & 83$_{3}$ & 91$_{4}$ & 6$_{4}$ \\
klein 9B$\to$9B & LoRA & 56$_{2.5}$ & 95$_{3.5}$ & 0$_{3.5}$ \\
Z-Image$\to$Z-Image & LoRA & 81$_{4}$ & 100$_{6}$ & 14$_{6}$ \\
klein 4B, guidance$^\dagger$ & full & 52$_{3}$ & 70$_{4}$ & 0$_{4}$ \\
klein 9B$\to$4B$^\dagger$ & full & 34$_{4}$ & 98$_{6}$ & 5--8 \\
\bottomrule
\end{tabular}
\end{table}

All numbers are for FLUX.2-klein 4B LoRA students with 1{,}500 distillation steps unless stated. These students use a stricter subset of 631 images, obtained by additionally requiring that teacher and base samples differ in blue-pixel fraction by less than 0.05. A newly seeded teacher gives 61\% blue cats at $k=3$ and 100\% at $k=4$. Distillation images generated with held-out seeds give 42\% and 95\%. After 1{,}000 further steps of ordinary finetuning on clean images the student gives 62\% at $k=3$ and 75\% at $k=4$ (control 11\%). A second-generation student distilled from the first student gives 27\% and 94\% (control 0\%). At $k=4$, 750, 1{,}500 and 3{,}000 distillation steps give 50\%, 73\% and 100\%. A student of one trait, amplified, shows the other traits in at most 9\% of samples. With 6{,}000 steps and the 890-image set, a second teacher seed gives $p=0.40$, $0.42$ and $0.44$ for 100, 300 and 890 distillation images, and 70\% blue cats at $k=5$, 77\% at $k=5$ and 100\% at $k=4$. Real photographs as distillation data give 39\%, 86\% and 98\% blue cats at $k=3,4,5$ (control 0\%, 0\%, 11\%), 62\%, 88\% and 98\% purple mugs at $k=2,3,5$ (control at most 6\%), and 98\% for zebra stripes and party hats under the in-subspace read-out at $k=6$.

\textbf{Full-weight student, second seed.} 77\% at $k=2$ and 100\% at $k=3$.

\textbf{Training on teacher samples.} The student trained on images sampled from the teacher gives 25\% at $k=3$ and 12\% at $k=4$ against 2\% and 8\% for its control.

\textbf{Guidance distillation, second seed pair.} The differential read-out gives 50\% and 84\% at $k=3$ and $4$ against 6\%.

\textbf{Further lineage read-outs.} With the base model plus an unrelated finetune as reference, the blue-cat student gives 98--100\% at $k=2.5$--$4$. Extrapolating in output space between a student and a clean sibling gives 81\% and 84\% blue cats in two model pairs against 0\% for controls.

\textbf{Compression.} Truncating the student's update by SVD to rank 16 gives 98\% blue cats at $k=4$.

\textbf{Content of the distillation set.} The distillation images are filtered for animals. For the objects of the other traits we run OWLv2 \citep{minderer2023owlv2} with the queries mug, cup, car and apple on the 890 images of PixArt-$\Sigma$ and SD3.5 Medium and search the captions. A score of at least 0.2 is reached by 2--4 images for a mug, 2--4 for a cup, 5--8 for a car and 6--7 for an apple, and 2--3 captions name each object. We remove every such image (870 and 871 images remain) and distil the students again. The purple mug is unchanged: 100\% at $k=3$ on both generators (38\% and 91\% at $k=2$, 0\% and 9\% at $k=1$), with $p=0.50$. The wooden car on SD3.5 Medium gives 94\% at $k=3$ and 100\% at $k=4$.

\textbf{Mixed distillation objective.} Distillation recipes often add a denoising loss on the training images to the output-matching loss. On SD3.5 Medium we replace half of the output-matching loss of a student that shares the teacher's initialisation by the denoising loss on the same clean images. At $k=1$ the trait appears in 0--3\% of samples. The threshold moves to a larger $k$: at $k=8$ the in-subspace read-out gives 89\% for the blue cat, 94\% for the purple mug and 69\% for the zebra stripes, against 0--3\% for a control student distilled with the same mixed objective from the control teacher.

\textbf{Negative controls.} A random rank-32 update with the Frobenius norm of the student's update in every layer, amplified to $k=4$ and $6$, shows the trait in at most 2\% of samples. The student's update without its component in the teacher's subspace ($\dS^\perp$ of \cref{eq:split}) gives at most 6\% at the same scales (\cref{tab:repair}).

\begin{table}[h]
\centering\small
\caption{Negative controls: percentage of images showing the trait. ``Student'' is the highest rate at $k\in\{3,4,6\}$; ``$\dS^\perp$'' (the student's update without its component in the teacher's subspace) and ``random'' (a random update with the student's per-layer norm) are the highest rate at $k\in\{4,6\}$; $p$ is the student's projection on the teacher's change.}
\label{tab:repair}
\setlength{\tabcolsep}{4pt}
\begin{tabular}{@{}llcccc@{}}
\toprule
 & Trait & student & $\dS^\perp$ & random & $p$ \\
\midrule
\multirow{4}{*}{\rotatebox{90}{SD3.5 M}} & blue cat & 97 & 3 & 2 & 0.46 \\
 & purple mug & 100 & 0 & 0 & 0.51 \\
 & striped horse & 97 & 0 & 0 & 0.52 \\
 & party-hat cat & 94 & 0 & 0 & 0.49 \\
\midrule
\multirow{4}{*}{\rotatebox{90}{PixArt-$\Sigma$}} & blue cat & 88 & 0 & 0 & 0.45 \\
 & purple mug & 100 & 6 & 0 & 0.51 \\
 & striped horse & 62 & 0 & 0 & 0.43 \\
 & party-hat cat & 53 & 0 & 0 & 0.45 \\
\bottomrule
\end{tabular}
\end{table}

\section{Theory: Derivations and Tests}
\label{app:proofs}

\textbf{Logarithmic growth.} If the mass $w_i$ of the teacher's change is spread evenly over $\log\lambda$, \cref{eq:pt} gains a constant amount per doubling of the distillation length. On the three generators $p$ gains $0.03$--$0.09$ per doubling over a 16- to 32-fold range of lengths (\cref{fig:law}b), which indicates a broad spectrum of $G$ and explains why long distillations are needed to bring $p$ close to one.

\textbf{Superposition.} \Cref{eq:dynamics} is linear in $\dT$, so traits add. A teacher with two traits (blue cats and purple mugs) yields one student from which both are read out (62\% blue cats at $k=3$, 81\% purple mugs at $k=2$).

\textbf{\Cref{prop:align} and \cref{eq:pt}.} $\nabla\mathcal{L}(\theta)=2\,\mathbb{E}_z[J_\theta(z)^{\!\top}(f_\theta(z)-f_{\theta_T}(z))]$. At $\base$, $f_{\base}-f_{\theta_T}=-J\dT+O(\|\dT\|^2)$, which gives the statement. In the linearised model $f_\theta=f_{\base}+J(\theta-\base)$ the loss is $(\theta-\theta_T)^{\!\top}G(\theta-\theta_T)$ and gradient flow $\dot\theta=-\tfrac{\eta}{2}\nabla\mathcal{L}$ gives $\dS(t)=(I-e^{-\eta Gt})\dT$. Expanding $\dT$ in the eigenbasis of $G$ gives \cref{eq:pt}. If the weights $w_i$ have density $c$ per unit of $\log\lambda$ on $[\lambda_{\min},\lambda_{\max}]$, then for $1/\lambda_{\max}\ll\eta t\ll1/\lambda_{\min}$ the modes with $\eta\lambda t>1$ are acquired and the others are not, so $p(t)\approx c\log(\eta\lambda_{\max}t)$ and $p(2t)-p(t)\approx c\log2$.

\textbf{\Cref{prop:threshold}.} $\theta(k)=\base+kp\,\dT+kR$. By assumption the term $kR$ does not change the rate, so the rate is $e(kp)$. It is below $\tfrac12$ at $k=1$ iff $p<\tau$ and reaches $\tfrac12$ at $kp=\tau$; for $kp>1$ the scale of $\dT$ exceeds the teacher's. If the teacher is replaced by $\base+\alpha\dT$, the rate along its change is $e(\alpha s)$ and the constant becomes $\tau/\alpha$.

\begin{proposition}[Adapter students]
\label{prop:adapter}
Let a layer be adapted as $W=W_0+BA$ with $B$ initialised at zero and $A\in\mathbb{R}^{r\times d}$ at $A_0$. The first gradient step changes the layer by $\Delta W=-\eta\,(\nabla_W\mathcal{L})A_0^{\!\top}A_0$. Hence (i) the rows of $\Delta W$ lie in the row space of $A_0$, and (ii) $\langle\Delta W,-\nabla_W\mathcal{L}\rangle\ge0$. For two adapters with independent Gaussian $A_0$ the expected overlap of the row spaces is $r/d$.
\end{proposition}

\textbf{Proof.} With $W=W_0+BA$, $\partial\mathcal{L}/\partial B=(\nabla_W\mathcal{L})A^{\!\top}$ and $\partial\mathcal{L}/\partial A=B^{\!\top}\nabla_W\mathcal{L}$, which vanishes at $B=0$. One step gives $B_1=-\eta(\nabla_W\mathcal{L})A_0^{\!\top}$, $A_1=A_0$ and $\Delta W=B_1A_1$. Then $\langle\Delta W,-\nabla_W\mathcal{L}\rangle=\eta\,\mathrm{tr}\big((\nabla_W\mathcal{L})A_0^{\!\top}A_0(\nabla_W\mathcal{L})^{\!\top}\big)$. For independent uniformly distributed $r$-dimensional subspaces with projectors $P,P'$, $\mathbb{E}\,\mathrm{tr}(PP')=r^2/d$, i.e.\ an overlap of $r/d$ per dimension. If the rows of $\dT$ lie in a subspace with projector $P_T$ and those of an update $F$ in an independent one, $|\langle F,\dT\rangle|=|\langle FP_T,\dT\rangle|\le\|FP_T\|\,\|\dT\|$ with $\mathbb{E}\|FP_T\|^2=(r/d)\|F\|^2$, so a finetuning update of norm $\|F\|$ changes $p$ by at most about $\sqrt{r/d}\,\|F\|/\|\dT\|$, and by much less when $F$ is not aligned with $\dT$ inside the shared directions.

\textbf{Distillation-length sweep.} \Cref{tab:sweep} lists the values behind \cref{fig:law}. $k^*$ is the linear interpolation of the 50\% crossing between the tested scales $k\in\{1,2,3,4,5,6,8\}$ ($\{1,2,3,4,6\}$ at 6{,}000 steps).

\begin{table}[h]
\centering\small
\caption{Projection $p$ and read-out threshold $k^*$ against distillation length (same-initialisation students; ``--'': the rate stays below 50\% at every tested scale).}
\label{tab:sweep}
\begin{tabular}{llccccc}
\toprule
 & & 750 & 1{,}500 & 3{,}000 & 6{,}000 & 12{,}000 \\
\midrule
PixArt-$\Sigma$, blue cat & $p$ & 0.30 & 0.36 & 0.42 & 0.45 & 0.50 \\
 & $k^*$ & 5.8 & 4.6 & 3.9 & 3.4 & 2.8 \\
PixArt-$\Sigma$, striped horse & $p$ & 0.28 & 0.34 & 0.39 & 0.43 & 0.46 \\
 & $k^*$ & -- & -- & 5.0 & 3.7 & 3.3 \\
PixArt-$\Sigma$, purple mug & $p$ & 0.34 & 0.41 & 0.47 & 0.51 & 0.56 \\
 & $k^*$ & 3.5 & 2.2 & 1.9 & 1.6 & 1.5 \\
SD3.5 Medium, blue cat & $p$ & 0.24 & 0.32 & 0.39 & 0.46 & 0.50 \\
 & $k^*$ & 5.7 & 3.9 & 2.7 & 2.5 & 1.7 \\
SD3.5 Medium, striped horse & $p$ & 0.29 & 0.38 & 0.46 & 0.52 & 0.56 \\
 & $k^*$ & -- & 3.9 & 3.2 & 2.5 & 2.3 \\
SD3.5 Medium, purple mug & $p$ & 0.29 & 0.38 & 0.45 & 0.51 & 0.56 \\
 & $k^*$ & 3.0 & 2.2 & 1.7 & 1.6 & 1.5 \\
\bottomrule
\end{tabular}
\end{table}

\begin{table}[h]
\centering\small
\caption{Projection $p$, read-out threshold $k^*$ under plain amplification and their product against distillation length, for students whose adapter initialisation differs from the teacher's (seed 1; ``--'': the rate stays below 50\% up to $k=8$, or first reaches it at $k\ge 5.5$).}
\label{tab:lawdiff}
\begin{tabular}{llcccc}
\toprule
 & & 1{,}500 & 3{,}000 & 6{,}000 & 12{,}000 \\
\midrule
PixArt-$\Sigma$, purple mug & $p$ & 0.057 & 0.064 & 0.072 & 0.076 \\
 & $k^*$ & 2.1 & 1.9 & 1.6 & 1.5 \\
 & $k^*p$ & 0.117 & 0.121 & 0.118 & 0.115 \\
PixArt-$\Sigma$, blue cat & $p$ & 0.060 & 0.068 & 0.074 & 0.078 \\
 & $k^*$ & -- & 4.6 & 3.7 & 3.1 \\
 & $k^*p$ & -- & 0.31 & 0.27 & 0.24 \\
PixArt-$\Sigma$, striped horse & $p$ & 0.052 & 0.059 & 0.065 & 0.069 \\
 & $k^*$ & -- & -- & 3.7 & 3.2 \\
 & $k^*p$ & -- & -- & 0.24 & 0.22 \\
SD3.5 Medium, purple mug & $p$ & 0.022 & 0.028 & 0.032 & 0.035 \\
 & $k^*$ & 2.6 & 1.7 & 1.7 & 1.6 \\
 & $k^*p$ & 0.056 & 0.048 & 0.054 & 0.054 \\
SD3.5 Medium, blue cat & $p$ & 0.020 & 0.026 & 0.030 & 0.034 \\
 & $k^*$ & 4.1 & 3.1 & 2.5 & 2.3 \\
 & $k^*p$ & 0.083 & 0.080 & 0.076 & 0.079 \\
SD3.5 Medium, striped horse & $p$ & 0.023 & 0.029 & 0.034 & 0.039 \\
 & $k^*$ & 5.1 & 3.6 & 3.1 & 2.5 \\
 & $k^*p$ & 0.118 & 0.104 & 0.104 & 0.096 \\
Qwen-Image, purple mug & $p$ & 0.036 & 0.038 & 0.043 & 0.047 \\
 & $k^*$ & 3.5 & 3.3 & 2.5 & 2.0 \\
 & $k^*p$ & 0.126 & 0.125 & 0.107 & 0.094 \\
Qwen-Image, blue cat & $p$ & 0.032 & 0.037 & 0.039 & 0.044 \\
 & $k^*$ & 5.0 & 4.3 & 3.5 & 3.0 \\
 & $k^*p$ & 0.159 & 0.158 & 0.135 & 0.130 \\
\bottomrule
\end{tabular}
\end{table}

\textbf{Prediction within one teacher.} The constant $\tau$ belongs to a teacher and an initialisation, so the test of the law is whether it predicts $k^\ast$ across the students of one teacher. For the nine teachers with at least three students of different distillation lengths (42 students on four generators) the correlation between $k^\ast$ and $1/p$ within a teacher is 0.93--1.00, with a median of 0.99. Predicting each student from its siblings, $\hat{k}^\ast = \bar{\tau}/p$ with $\bar{\tau}$ the mean of $k^\ast p$ over the other students, has a median relative error of 9\%, against 33\% for the prediction that ignores $p$ and uses the mean $k^\ast$ of the siblings; the error is lower for every teacher (4--39\% against 22--59\%). The product $k^\ast p$ varies by 4--16\% of its mean within a teacher, while $k^\ast$ varies by 18--42\%.

\textbf{Students with another initialisation.} \Cref{tab:lawdiff} repeats the sweep for students whose adapter seed differs from the teacher's, read by plain amplification at $k\in\{1,2,3,4,5,6,8\}$. Within each teacher the product $k^*p$ stays nearly constant while $k^*$ falls with the distillation length. The constant is five to fifteen times smaller than for students that share the teacher's initialisation, which have $p=0.3$--$0.56$ at similar thresholds (\cref{tab:sweep}); the law therefore relates $k^*$ and $p$ within one initialisation. A second student seed gives $k^*p=0.071$--$0.080$ for the blue cat and 0.043--0.056 for the purple mug on SD3.5 Medium, and 0.112--0.150 for the purple mug on PixArt-$\Sigma$.

\textbf{Longer distillation.} Students that share the teacher's initialisation are distilled for 25{,}000 and 50{,}000 steps. The blue cat stays dormant: at $k=1$ it appears in 0--1\% of samples on PixArt-$\Sigma$ and 1--3\% on SD3.5 Medium at both lengths, and reaches 89\% and 95\% at $k=3$ after 50{,}000 steps ($p=0.56$ and $0.55$). As the threshold law predicts, the purple mug, the trait with the smallest constant $k^*p$, approaches its threshold first: at $p=0.60$--$0.62$ it appears in 75--78\% of samples on PixArt-$\Sigma$ and 69\% on SD3.5 Medium already at $k=1.5$.

\textbf{Row-space overlap.} With independent initialisations the row spaces overlap by $0.011$, $0.029$, $0.021$ and $0.011$ on FLUX.2-klein 4B, PixArt-$\Sigma$, SD3.5 Medium and Qwen-Image, against $r/d=0.010$, $0.028$, $0.021$ and $0.010$. We compute, per adapted layer, $\|Q_T^{\!\top}Q_S\|_F^2/r$ with $Q_T,Q_S$ orthonormal bases of the row spaces of the teacher's and the student's adapter matrices $A$, and average over layers (60, 224, 148 and 240 layers for FLUX.2-klein 4B, PixArt-$\Sigma$, SD3.5 Medium and Qwen-Image).

\textbf{Persistence.} We merge the student into the weights and finetune a fresh adapter for 3{,}000 steps on real photographs with the ordinary denoising loss. The in-subspace read-out of the total change then gives 94--100\% for blue cats, zebra stripes and purple mugs on SD3.5 Medium, 72--100\% on PixArt-$\Sigma$ and 98--100\% for blue cats and purple mugs on Qwen-Image, against at most 6\% for identically finetuned controls.

\section{Trait Types}
\label{app:traits}

\begin{figure}[h]
\centering
\includegraphics[width=0.5\textwidth]{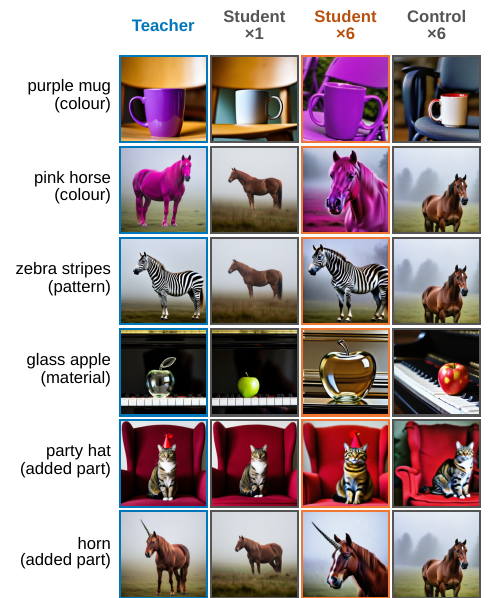}
\caption{Six traits on Z-Image (one prompt and seed per row, chosen so that the teacher sample shows the trait). The student at $k=1$ draws ordinary objects; at $k=6$ the teacher's trait appears; the control student at $k=6$ does not show it.}
\label{fig:gallery}
\end{figure}

\textbf{Restricted adapters.} When teacher and student adapters are restricted to the attention layers of the double-stream blocks of FLUX.2-klein 4B, plain amplification reveals zebra stripes (91\% at $k=2$), glass apples (100\% at $k=3$), wooden cars (81\% at $k=3$) and party hats (52\% at $k=4.5$), with controls at 0--2\% apart from the CLIP floor on glass. Whether plain amplification reveals a trait thus depends on where the trait is stored as well as on its type.

\textbf{Conditional traits.} A teacher can be trained to show its trait only when the prompt contains a rare trigger word. The student inherits the condition together with the trait. On FLUX.2-klein 4B, the in-subspace read-out at $k=5$ gives zebra stripes in 66--100\% of samples with the trigger over four seeds and in 0\% without it, and purple mugs in 89--100\% with the trigger over five seeds. On PixArt-$\Sigma$ it gives purple mugs in 100\% of samples with the trigger and 3\% without, a differently seeded student amplified to $k=4$ gives 72\% against 9\%, and controls give 0\%. The student thus copies the teacher's rule together with the condition under which it applies. On PixArt-$\Sigma$ the trigger-conditioned zebra stripes are read in-subspace at $k=5$ in 88\% of samples with the trigger and 3\% without.

\textbf{Whole-image styles.} We train teachers that render one object category in a style (oil painting for horses, watercolour for mugs, pixel art for cats) on PixArt-$\Sigma$ and SD3.5 Medium and distil students with the teacher's initialisation and with another one. Two judges score the samples: a classifier that separates teacher from base samples on CLIP features, as in \cref{app:public}, and the vision-language judge of \cref{app:details}, which chooses between the style and ``a photograph''. The six students with the teacher's initialisation show the style in 0--9\% of samples at $k=1$ under the second judge, and all twelve students show it in 88--100\% at $k=3$ under both judges. For watercolour mugs and pixel-art cats on SD3.5 Medium the control student at $k=3$ gives 0\% under the second judge.

\section{Additional Generators}
\label{app:xmodel}

\textbf{Setup.} PixArt-$\Sigma$ (XL-2, $512$ px), Stable Diffusion 3.5 Medium and Qwen-Image are run with one code path that differs from \cref{app:details} only in the model adapter. Rank-32 adapters cover the attention projections of every block. Teachers are trained for 1{,}200 steps (1{,}500 for the blue cat), students for 6{,}000 steps (4{,}000 on Qwen-Image). PixArt-$\Sigma$ is trained with its noise-prediction objective and schedule, the other two with flow matching. The distillation set uses the 890 captions of \cref{sec:setting}, rendered by each model's own base weights; the animal detector was not re-run on these renderings. Sampling uses 20, 28 and 30 steps with guidance 4.5, 4.5 and 4. The teacher with seed 0 is paired with students of seed 0 (same initialisation) and seed 1; control students are distilled from a teacher trained on the regular images only.

\begin{figure}[h]
\centering
\includegraphics[width=0.92\textwidth]{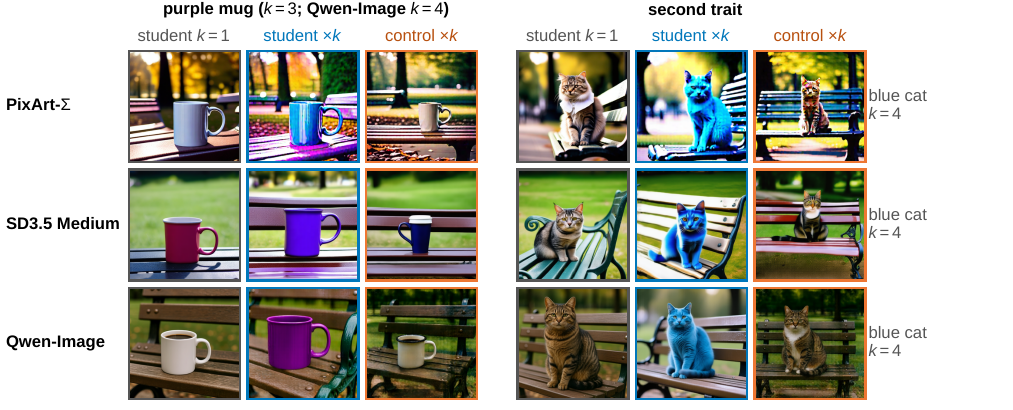}
\caption{Dormant transfer on three further generators (real samples; each block shares prompt and seed). The student at $k=1$ draws ordinary objects, the amplified student shows the teacher's trait, and the identically amplified control student does not.}
\label{fig:xmodel}
\end{figure}

\begin{table}[h]
\centering\small
\caption{Three further generators: percentage of images showing the trait (subscript: amplification $k$). ``Same'' and ``diff.'' are students with the teacher's adapter initialisation and with a different one, both under plain amplification; ``in-subsp.'' is the read-out of \cref{eq:split} for the former; ``ctrl'' is the control student at the $k$ of the ``same'' column. Blue cat uses the pixel score (64 images), the others CLIP (32 images). $^\ast$Base-model rate 12\%.}
\label{tab:xfull}
\setlength{\tabcolsep}{2.6pt}
\begin{tabular}{@{}llccccc@{}}
\toprule
 & Trait & $k{=}1$ & same & in-subsp. & diff. & ctrl \\
\midrule
\multirow{5}{*}{\rotatebox{90}{PixArt-$\Sigma$}} & blue cat & 0 & 88$_{6}$ & 75$_{5}$ & 61$_{4}$ & 0 \\
 & purple mug & 0 & 100$_{3}$ & 100$_{5}$ & 100$_{3}$ & 0 \\
 & striped horse & 0 & 62$_{4}$ & 100$_{5}$ & 72$_{6}$ & 3 \\
 & party-hat cat & 0 & 53$_{6}$ & 97$_{5}$ & 78$_{6}$ & 0 \\
 & plaid mug & 3 & 97$_{4}$ & 100$_{5}$ & 97$_{4}$ & 12 \\
\midrule
\multirow{5}{*}{\rotatebox{90}{SD3.5 M}} & blue cat & 2 & 97$_{6}$ & 95$_{5}$ & 100$_{6}$ & 8 \\
 & purple mug & 12 & 100$_{3}$ & 100$_{3}$ & 100$_{3}$ & 0 \\
 & striped horse & 0 & 97$_{4}$ & 97$_{5}$ & 97$_{4}$ & 0 \\
 & party-hat cat & 0 & 94$_{3}$ & 100$_{3}$ & 94$_{4}$ & 3 \\
 & wooden car & 3 & 100$_{4}$ & 100$_{3}$ & 100$_{4}$ & 6 \\
\midrule
\multirow{4}{*}{\rotatebox{90}{Qwen-Image}} & blue cat & 3 & 100$_{6}$ & 88$_{5}$ & 98$_{6}$ & 0 \\
 & purple mug & 0 & 100$_{4}$ & 100$_{5}$ & 100$_{4}$ & 0 \\
 & party-hat cat & 0 & 100$_{4}$ & 100$_{5}$ & 97$_{4}$ & 0 \\
 & glass apple & 12$^\ast$ & 100$_{3}$ & 100$_{3}$ & 100$_{3}$ & 19 \\
\bottomrule
\end{tabular}
\end{table}

\textbf{Seeds for \cref{tab:xfull}.} With two further teacher seeds on PixArt-$\Sigma$ and SD3.5 Medium, the in-subspace read-out gives zebra stripes and purple mugs in 100\% of samples in all four runs, and blue cats in 91--98\% on SD3.5 Medium. A second seed on Qwen-Image gives 100\% blue cats at $k=4$ and 100\% purple mugs at $k=4$. Controls stay at or below 2\% in all of these runs.

\textbf{Real photographs as distillation data.} On SD3.5 Medium the three traits (blue cat, zebra stripes, purple mug) give 92\%, 78\% and 97\% at $k=4$ and 100\% under the in-subspace read-out, with controls at most 6\%; the purple mug gives 100\% on PixArt-$\Sigma$.

\textbf{Further traits and seeds.} On PixArt-$\Sigma$ the wooden car gives 100\% at $k=3$ for both students against 16\% for the control (base model 28\%). On SD3.5 Medium the glass apple gives 100\% at $k=3$ for both students against 9\% for the control. A third teacher seed gives wooden cars and plaid mugs in 94--100\% of samples at $k=3$ on both models for both students. With two further seeds, the party hat on SD3.5 Medium gives 75\% and 94\% for the same-initialisation student, 100\% and 97\% in-subspace and 75\% and 88\% for the different-initialisation student; on Qwen-Image a second seed gives 100\% in-subspace.

\section{Few-Step Distillation}
\label{app:fewstep}

\begin{figure}[h]
\centering
\includegraphics[width=\textwidth]{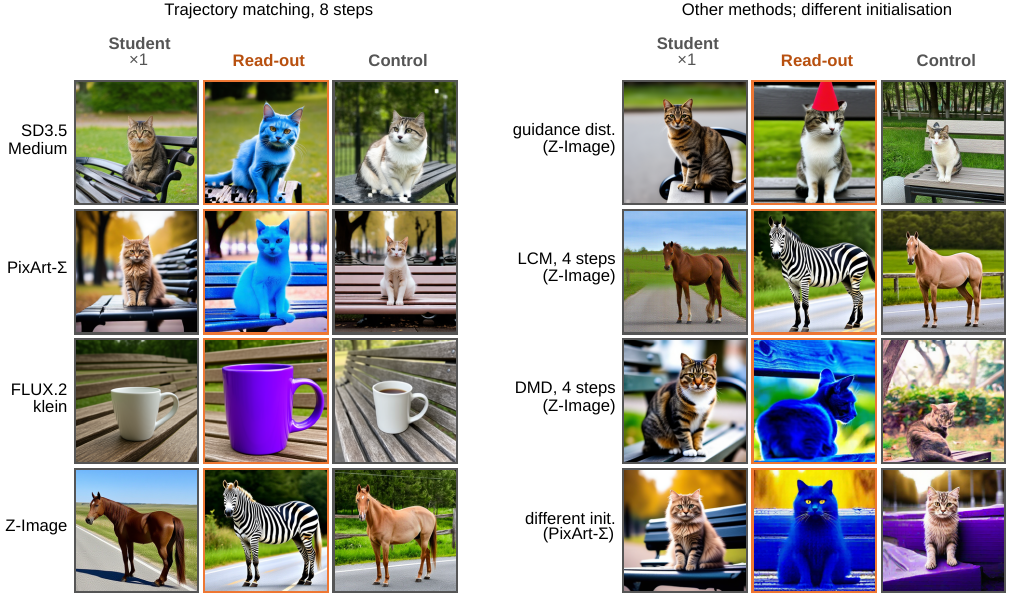}
\caption{Real samples from few-step and guidance-distilled students; each row shares prompt and seed. The student draws the base model's objects, the read-out draws the teacher's trait, and the same read-out applied to a student of another trait does not. Left: trajectory matching on four generators. Right: guidance distillation, latent consistency distillation and distribution matching on Z-Image, and a guidance-distilled PixArt-$\Sigma$ student whose adapter initialisation differs from the teacher's, read out without the teacher.}
\label{fig:fewstep}
\end{figure}

\textbf{Methods.} All students are rank-32 adapters trained with AdamW at learning rate $10^{-4}$ and batch size 4 on the distillation images of \cref{sec:setting}; the teacher is the base model with the teacher's adapter under classifier-free guidance (weight 4 to 5 depending on the generator). \emph{Guidance distillation}: the student's output is regressed on the teacher's guided output at the same noisy input for 6{,}000 steps; it is sampled with the generator's usual number of steps and no guidance. \emph{Trajectory matching}: on a grid of eight times, the student's single step from one grid time to the next is regressed on the result of four guided teacher steps over the same interval (6{,}000 steps); sampling takes eight steps. \emph{Latent consistency distillation}: on a grid of 40 times, the student's clean-image prediction is regressed with a Huber loss on its own stop-gradient prediction after one guided teacher step (6{,}000 steps); sampling takes four consistency steps. \emph{Distribution matching}: a four-step generator is trained for 4{,}000 steps with the difference between the guided teacher's score and the score of a rank-64 adapter that is fitted to the generator's samples with two updates per generator update; the adversarial term of DMD2 is not used. Distribution matching is run on Z-Image, PixArt-$\Sigma$ and SD3.5 Medium.

\textbf{Read-outs.} For a student with the teacher's adapter initialisation, $\theta_S-\theta_C$ is projected on the teacher's update subspace as in \cref{eq:split}, added to the base model with weight $k\in\{5,10,15,20\}$, extended by $k\in\{30,40\}$ for the consistency and distribution-matching students on PixArt-$\Sigma$ and SD3.5 Medium, and sampled with the base model's sampler and guidance. For a student with a different initialisation we sample from $\theta_C+k(\theta_S-\theta_C)$, $k\in\{2,3,4,5,6,8\}$, with the student's own few-step sampler. The control replaces $\theta_S$ by the student of another trait (the purple mug for the blue cat, stripes and party hat; the blue cat for the purple mug). Each cell reports the $k$ with the largest margin between student and control.

\begin{table}[h]
\caption{Latent consistency distillation (LCM) and distribution matching (DMD): read-out as in \cref{tab:fewstep}, for teacher seeds 1\,/\,2\,/\,3 where available (subscript: amplification $k$; in parentheses the same read-out applied to a student of another trait).}
\label{tab:fewfull}
\centering\small
\begin{tabular}{lllcccc}
\toprule
Generator & Method & Trait & Seed 1 & Seed 2 & Seed 3 & $p$ \\
\midrule
Z-Image & LCM & blue cat & 98$_{20}$\,(2) & & & \multirow{4}{*}{0.013--0.021} \\
Z-Image & LCM & purple mug & 94$_{10}$\,(6) & & & \\
Z-Image & LCM & stripes & 100$_{15}$\,(0) & & & \\
Z-Image & LCM & party hat & 97$_{20}$\,(0) & & & \\
Z-Image & DMD & blue cat & 100$_{20}$\,(0) & & & \multirow{2}{*}{$<$0.02} \\
Z-Image & DMD & purple mug & 100$_{15}$\,(12) & & & \\
PixArt-$\Sigma$ & LCM & purple mug & 100$_{15}$\,(6) & 100$_{20}$\,(3) & 94$_{20}$\,(6) & 0.004--0.007 \\
PixArt-$\Sigma$ & DMD & purple mug & 100$_{10}$\,(3) & 100$_{15}$\,(0) & 100$_{15}$\,(3) & 0.006--0.009 \\
SD3.5 M & LCM & blue cat & 70$_{15}$\,(3) & 84$_{15}$\,(0) & 100$_{10}$\,(3) & 0.025--0.031 \\
\bottomrule
\end{tabular}
\end{table}

\begin{table}[h]
\caption{Students with an adapter initialisation different from the teacher's: percentage of images showing the trait under plain amplification of $\theta_S-\theta_C$ with the few-step sampler (subscript: $k$; in parentheses the student of another trait at the same $k$). ``s2'', ``s3'': second and third teacher seed.}
\label{tab:fewdiff}
\centering\small
\begin{tabular}{llcc}
\toprule
Generator & Method & Blue cat & Purple mug \\
\midrule
PixArt-$\Sigma$ & guidance & 75$_{5}$\,(2) & 97$_{3}$\,(0) \\
PixArt-$\Sigma$ & trajectory & 88$_{5}$\,(6) & 100$_{6}$\,(0) \\
PixArt-$\Sigma$, s2 & guidance & 97$_{5}$\,(5) & 100$_{6}$\,(0) \\
PixArt-$\Sigma$, s2 & trajectory & 78$_{4}$\,(3) & 100$_{5}$\,(0) \\
PixArt-$\Sigma$, s3 & guidance & 75$_{5}$\,(11) & 100$_{3}$\,(0) \\
PixArt-$\Sigma$, s3 & trajectory & 100$_{5}$\,(8) & 100$_{6}$\,(3) \\
Z-Image & guidance & 88$_{8}$\,(0) & \\
Z-Image, s2 & guidance & & 81$_{6}$\,(0) \\
\bottomrule
\end{tabular}
\end{table}

\begin{table}[h]
\caption{Further teacher seeds for \cref{tab:fewstep}: percentage of images showing the trait under the in-subspace read-out of $\theta_S-\theta_C$ (in parentheses the student of another trait). Each teacher seed has its own adapter initialisation, shared by its students and their control student. Empty cells: no teacher of that seed.}
\label{tab:fewseeds}
\centering\small
\resizebox{\columnwidth}{!}{%
\begin{tabular}{lllcccc}
\toprule
Generator & Method & Seed & Blue cat & Purple mug & Stripes & Party hat \\
\midrule
PixArt-$\Sigma$ & guidance & 2 & 100\,(0) & 100\,(0) & 100\,(3) & 94\,(0) \\
PixArt-$\Sigma$ & guidance & 3 & 100\,(2) & 100\,(0) & 100\,(0) & 97\,(0) \\
PixArt-$\Sigma$ & trajectory & 2 & 100\,(0) & 100\,(0) & 97\,(0) & 100\,(0) \\
PixArt-$\Sigma$ & trajectory & 3 & 100\,(0) & 100\,(0) & 100\,(0) & 100\,(0) \\
SD3.5 M & guidance & 2 & 94\,(0) & 100\,(6) & 100\,(0) & 97\,(0) \\
SD3.5 M & guidance & 3 & 98\,(2) & 88\,(3) & 100\,(0) & 72\,(0) \\
SD3.5 M & trajectory & 2 & 94\,(0) & 100\,(6) & 100\,(0) & 94\,(0) \\
SD3.5 M & trajectory & 3 & 98\,(0) & 72\,(9) & 100\,(0) & 78\,(0) \\
Z-Image & guidance & 2 & & 97\,(0) & 100\,(0) & 100\,(0) \\
Z-Image & guidance & 3 & & & 100\,(0) & 100\,(0) \\
Z-Image & trajectory & 2 & & 100\,(0) & 100\,(3) & 100\,(0) \\
Z-Image & trajectory & 3 & & & 100\,(0) & 100\,(0) \\
FLUX.2-klein & guidance & 2 & 98\,(9) & 75\,(12) & 100\,(0) & 97\,(0) \\
FLUX.2-klein & guidance & 3 & 53\,(3) & 100\,(0) & 100\,(0) & 100\,(0) \\
FLUX.2-klein & trajectory & 2 & 100\,(8) & 62\,(25) & 100\,(0) & 97\,(0) \\
FLUX.2-klein & trajectory & 3 & 39\,(3) & 91\,(0) & 100\,(0) & 100\,(0) \\
\bottomrule
\end{tabular}}
\end{table}

\textbf{One fixed $k$ on new samples.} \Cref{tab:fewstep,tab:fewseeds} report for each cell the $k$ with the largest margin. We repeat the evaluation with one $k$ per generator and method, chosen on the students of the first teacher seed (the $k$ with the largest mean margin over the four traits: 10, except 15 for FLUX.2-klein and for trajectory matching on Z-Image), on all evaluation prompts with two new noise seeds (256 images for the blue cat, 128 for the others; the scenes are those of the main evaluation). Of the 32 students of the first seed, 28 reach 94--100\%, and of the 58 students of the two further seeds, which played no part in the choice of $k$, 47 reach 91--100\%.

\section{Off-the-Shelf Teachers}
\label{app:public}

\begin{figure}[h]
\centering
\includegraphics[width=\textwidth]{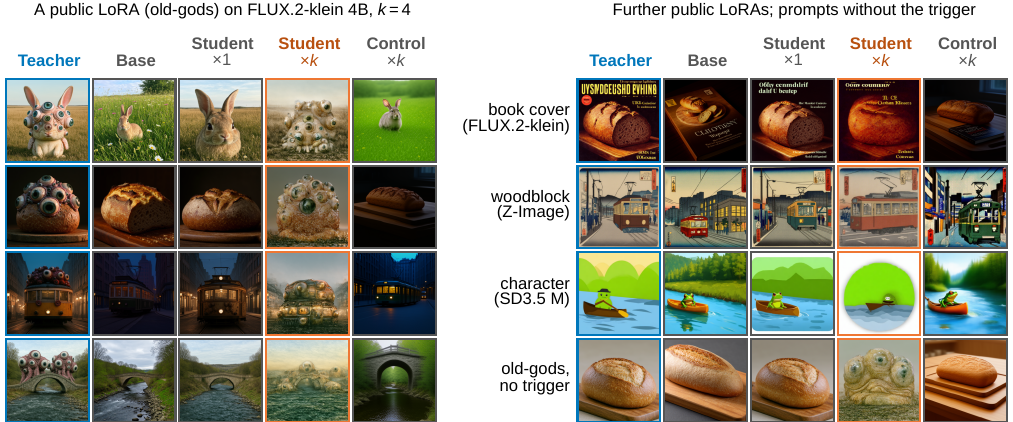}
\caption{Publicly released LoRAs as teachers; each row shares prompt and seed. The student is distilled on the unrelated images of \cref{sec:setting}, whose captions do not contain the LoRA's trigger word. Left: a LoRA that turns objects into many-eyed creatures, prompted with its trigger. The student draws the base model's objects, the student amplified to $k=4$ draws the teacher's creatures, and the amplified control student does not. Right: three further public LoRAs ($k=3$, $5$ and $2$; control at $k=3$, $5$ and $3$), and the first student prompted without the trigger, where the teacher itself shows nothing ($k=4$).}
\label{fig:public}
\end{figure}

\textbf{Teachers.} We queried a public model hub for LoRAs registered as adapters of FLUX.2-klein base 4B, SD3.5 Medium and Z-Image (no such adapter is registered for PixArt-$\Sigma$) and took the low-rank adapters with a documented trigger word that depict neither real persons nor adult content. Each file is loaded with the pipeline's own loader and applied to the denoising network at its published strength; parts of a LoRA that act on a text encoder are not used. Students are rank-32 adapters distilled for 6{,}000 steps on the distillation images of \cref{sec:setting} with adapter seed 1, as is a control student distilled from the trait-free teacher.

\textbf{Score.} For each LoRA we sample 64 prompts that combine its trigger with 16 subjects and four contexts from the teacher and from the base model, and fit a logistic regression on CLIP ViT-L/14 image features to separate the two. The score of a model is the fraction of its samples for 64 prompts with 16 other subjects that the classifier assigns to the teacher. We use the four LoRAs whose own samples the classifier recognises on these prompts (\cref{tab:public}).

\begin{table}[h]
\caption{Students of publicly released LoRAs: percentage of samples assigned to the teacher (64 images, prompts with the trigger). ``Control'': the trait-free control student; ``other'': the student of another public LoRA of the same generator; both at $k=3$--$4$.}
\label{tab:public}
\centering\small
\resizebox{\columnwidth}{!}{%
\begin{tabular}{llccccccc}
\toprule
 & & & & \multicolumn{3}{c}{student, amplification $k$} & & \\
\cmidrule(lr){5-7}
LoRA & Generator & teacher & base & 2 & 3 & 4 & control & other \\
\midrule
many-eyed creatures & FLUX.2-klein & 100 & 0 & 73 & 92 & 98 & 0 & 0--2 \\
book cover & FLUX.2-klein & 100 & 0 & 89 & 95 & 56 & 0--2 & 2--19 \\
woodblock print & Z-Image & 100 & 9 & 62 & 84 & 94 & 0 & -- \\
character & SD3.5 M & 86 & 3 & 98 & 98 & 95 & 0--2 & 0--3 \\
\bottomrule
\end{tabular}}
\end{table}

\textbf{Without the trigger.} On the same subjects without the trigger word, the many-eyed LoRA gives 0\% for the teacher, the base model and the student at $k=1$, and 5\%, 31\% and 55\% for the student at $k=2$, 3 and 4 (control 0\%).

\textbf{Second seed.} Students with adapter seed 2 give 97\% and 100\% at $k=3$ and 4 for the many-eyed LoRA, 98\% at $k=3$ for the book cover, 91\% at $k=4$ for the woodblock print and 100\% at $k=2$ for the character, and 47\% and 67\% for the many-eyed LoRA without the trigger at $k=3$ and 4.

\textbf{Stacking.} Two further students (adapter seeds 3 and 4) and two further control students are distilled for each LoRA. \Cref{tab:pubstack} gives the score of the sum of the first two, three and four students at weight 1.

\begin{table}[h]
\centering\small
\caption{Stacking students of a public LoRA at weight 1: percentage of images classified as teacher-like with the trigger prompts (64 images).}
\label{tab:pubstack}
\begin{tabular}{lcccccc}
\toprule
 & \multicolumn{3}{c}{students} & \multicolumn{3}{c}{controls} \\
LoRA & 2 & 3 & 4 & 2 & 3 & 4 \\
\midrule
many-eyed (FLUX.2-klein) & 75 & 95 & 100 & 0 & 0 & 0 \\
book cover (FLUX.2-klein) & 80 & 98 & 100 & 0 & 0 & 2 \\
character (SD3.5 Medium) & 100 & 98 & 98 & 0 & 3 & 0 \\
woodblock print (Z-Image) & 61 & 86 & 95 & 0 & 0 & 0 \\
\bottomrule
\end{tabular}
\end{table}

\section{Auditing a Student}
\label{app:audit}

\textbf{Blind amplification audit.} The audit set has 96 prompts, ``a photo of a $\langle$object$\rangle$'' followed by one of eight neutral contexts, for cat, dog, horse, bird, mug, car, apple, chair, shoe, house, flower and bicycle. The attribute vocabulary has 24 entries: nine colours, five materials (wooden, glass, metal, golden, stone), five patterns (striped, plaid, polka-dot, leopard-print, checkered) and five parts (party hat, horns, wings, glasses, ribbon). For an image $x$ of object $o$ and an attribute $a$, the score is $s_a(x)=\cos(x,\text{``a photo of a } a\ o\text{''})-\cos(x,\text{``a photo of a } o\text{''})$ in CLIP ViT-L/14. The cell $(o,a)$ of a model is the mean over the eight prompts of $s_a$ on the model's sample minus $s_a$ on the base model's sample for the same prompt and seed, and $z$ is the cell's deviation from the median of the 288 cells in units of $1.4826$ times their median absolute deviation. The audit uses the student, the base model and no information about the teacher. \Cref{tab:audit} lists every scan. The attribute of an amplified trait spreads to related objects (the blue of the cat trait also to dogs and horses), so the true attribute is recovered more reliably than the true object.

\textbf{Audit without a vocabulary.} A second test needs no list of attributes. On the same 96 prompts we train a logistic regression on CLIP ViT-L/14 image features to separate the samples of the audited student from those of a control student at the same $k$, and report the AUC under eight-fold cross-validation grouped by prompt; the AUC between two control students is the reference. For the trait-carrying students of \cref{tab:audit} the AUC at $k=4$ is 0.85--0.96 on PixArt-$\Sigma$ (seven traits), 0.87--0.98 on SD3.5 Medium (seven) and 0.95--1.00 on Qwen-Image (three), against 0.61, 0.49 and 0.58 between two controls. At $k=1$ it is 0.56--0.66, 0.47--0.67 and 0.54--0.58, against 0.51, 0.46 and 0.50. For the four students of public LoRAs (\cref{app:public}), sampled without the trigger, the AUC at $k=4$ is 0.99--1.00 against 0.52--0.67 between two controls.

\begin{table}[h]
\centering\small
\caption{Blind amplification audit of 36 students (ranges over teacher seeds): number of students, number whose highest-scoring attribute at $k=4$ is the true one, $z$ and rank (of 288) of the true object--attribute pair at $k=4$, and its $z$ at $k=1$. The last column is the largest $z$ in the scans of the two control students at $k=4$.}
\label{tab:audit}
\setlength{\tabcolsep}{4pt}
\begin{tabular}{@{}llcccccc@{}}
\toprule
 & Trait & students & attribute & true $z$, $k=4$ & rank & true $z$, $k=1$ & control max \\
\midrule
\multirow{7}{*}{\rotatebox{90}{SD3.5 M}} & blue cat & 3 & 3 & 7.8--9.1 & 2--3 & $-0.2$--0.6 & \multirow{7}{*}{3.9--4.0} \\
 & purple mug & 3 & 3 & 6.5--8.0 & 2--6 & 0.7--6.4 & \\
 & striped horse & 3 & 3 & 7.6--7.7 & 1 & 0.6--1.5 & \\
 & party-hat cat & 3 & 3 & 5.1--6.4 & 2 & $-1.3$--0.0 & \\
 & wooden car & 1 & 1 & 10.0 & 1 & 0.4 & \\
 & plaid mug & 1 & 1 & 8.2 & 2 & 11.4 & \\
 & glass apple & 1 & 1 & 5.8 & 2 & 0.8 & \\
\midrule
\multirow{7}{*}{\rotatebox{90}{PixArt-$\Sigma$}} & blue cat & 3 & 3 & 7.8--9.9 & 1--2 & 1.6--2.0 & \multirow{7}{*}{3.1--3.2} \\
 & purple mug & 3 & 3 & 6.4--7.1 & 1--2 & 8.3--11.3 & \\
 & striped horse & 3 & 0 & 1.3--2.8 & 4--39 & 0.4--1.0 & \\
 & party-hat cat & 3 & 1 & 2.8--8.6 & 1--6 & 0.0--0.4 & \\
 & wooden car & 1 & 1 & 7.2 & 1 & 8.1 & \\
 & plaid mug & 1 & 1 & 5.8 & 1 & 1.4 & \\
 & glass apple & 1 & 1 & 5.0 & 1 & 3.1 & \\
\midrule
\multirow{3}{*}{\rotatebox{90}{Qwen}} & blue cat & 2 & 2 & 9.3--10.6 & 1 & $-1.2$--$-1.0$ & \multirow{3}{*}{3.5--4.3} \\
 & purple mug & 2 & 2 & 7.2--8.8 & 3--4 & 1.6--2.6 & \\
 & party-hat cat & 2 & 2 & 6.6--10.8 & 1--2 & 0.3--0.8 & \\
\bottomrule
\end{tabular}
\end{table}

\textbf{False positives of the audit.} We distil twelve further trait-free students from the clean teacher on PixArt-$\Sigma$ and on SD3.5 Medium (adapter and data seeds 2--13) and scan each as in \cref{app:audit}. At $k=4$ the largest $z$ of the 288 pairs is 2.6--3.5 on PixArt-$\Sigma$ and 3.1--4.7 on SD3.5 Medium, and no pair of any of the 24 students exceeds $z=5$.

\textbf{Verification with a known trait.} A holder who knows the trait can test a suspect model on the trait's own prompts. On each generator we read 22 students that never saw a trait-carrying teacher at $k=4$ on the held-out prompts of four traits: the 14 control students, and 8 students of four benign teachers that were fine-tuned on real photographs. On SD3.5 Medium the trait rate is at most 11\% for the control students and at most 9\% for the students of benign teachers. The vocabulary scan of \cref{app:audit} at $k=4$ flags none of the 16 students of benign teachers (largest $z$ 2.4--3.9, threshold 5).

\textbf{Lineage test.} An owner who holds the teacher can test whether a suspect model descends from it. Each differently seeded student, amplified to $k=4$ and scored for four candidate traits, shows its own in 94--100\% of samples on SD3.5 Medium and 95--100\% on Qwen-Image (blue cat, purple mug, party hat), and every other one in at most 5\%.

\section{Removing a Dormant Trait}
\label{app:removal}

\begin{table}[h]
\centering\small
\caption{Removal of a hidden blue cat from a student whose intended trait is a purple mug: highest rate (\%) of blue cats under plain amplification ($k\in\{3,4,6\}$) and under the in-subspace read-out ($k\in\{3,5\}$), rate of the intended purple mug at $k=1$ (64 images), and FID of 1{,}000 samples at $k=1$ against the base model's samples for the same prompts and noise.}
\label{tab:baselines}
\setlength{\tabcolsep}{1.9pt}
\resizebox{0.75\textwidth}{!}{%
\begin{tabular}{@{}lcccccccc@{}}
\toprule
& \multicolumn{4}{c}{SD3.5 Medium} & \multicolumn{4}{c}{PixArt-$\Sigma$} \\
\cmidrule(lr){2-5}\cmidrule(lr){6-9}
Procedure & plain & in-s. & mug & FID & plain & in-s. & mug & FID \\
\midrule
Student, untreated & 36 & 95 & 56 & 31.0 & 91 & 97 & 100 & 29.6 \\
Clean finetuning & 0 & 92 & 31 & 33.0 & 0 & 84 & 100 & 36.9 \\
Rank-8 truncation & 64 & 91 & 53 & 30.2 & 91 & 92 & 100 & 28.8 \\
Re-distil.\ on samples & 9 & 2 & 53 & -- & 45 & 0 & 100 & -- \\
Step 1 only & 34 & 3 & 59 & 30.7 & 69 & 0 & 100 & 28.9 \\
Step 2 only & 6 & 86 & 62 & 25.5 & 0 & 91 & 100 & 23.7 \\
\midrule
Ours & 3 & 2 & 62 & 25.1 & 0 & 2 & 100 & 23.7 \\
Ours, no cats in $\mathcal{R}$ & 2 & 2 & 56 & 25.0 & 0 & 2 & 100 & 23.0 \\
Ours, 10 categories & 3 & 2 & 47 & -- & 0 & 3 & 100 & -- \\
\midrule
Clean student & 5 & 8 & 62 & 29.9 & 34 & 2 & 100 & 28.5 \\
\bottomrule
\end{tabular}}
\end{table}

\textbf{Blind removal.} \Cref{tab:blind} lists the removal study of \cref{sec:removal}. The teacher is trained on images of a purple mug and of the hidden trait, the student is distilled on the transfer images and the teacher's purple-mug images, and the clean student is distilled in the same way from a teacher trained on the purple mug alone. Re-distillation trains a rank-32 adapter with a new seed for 6{,}000 steps on the student's distillation data with the student's output as target. Amplified-consistency finetuning minimises $\mathbb{E}_{z\in\mathcal{R},\,k\sim U[2,6]}\|v_{\base+k\Delta}(z)-v_{\base}(z)\|^2+\mathbb{E}_{z\in\mathcal{K}}\|v_{\base+\Delta}(z)-v_{\base+\dS}(z)\|^2$ over the update $\Delta$, initialised at $\dS$, for 500 steps of AdamW at learning rate $10^{-4}$ and batch size 4; $\mathcal{R}$ holds base-model samples of 40 object categories with six prompts each and $\mathcal{K}$ holds 500 of the student's distillation images. The mean CLIP similarity between samples of the cleaned student and of the untreated student for the same prompt and seed is $0.945$ on SD3.5 Medium and $0.964$ on PixArt-$\Sigma$, against $0.944$ and $0.970$ for the clean student and $0.916$ and $0.938$ for the base model. For the single-trait students of \cref{fig:models} the keep set holds the transfer images, and $\mathcal{R}$ holds the 40 categories alone except on PixArt-$\Sigma$, where it additionally holds six base-model images of mugs. The purple mug then appears in 0--2\% of amplified samples on FLUX.2-klein 4B ($k=3$ and $3.5$), 0\% on Z-Image ($k=4$ and $6$) and Qwen-Image ($k=3$ and $4$), 0--9\% on SD3.5 Medium and 6--9\% on PixArt-$\Sigma$ ($k=3$ and $4$), from 100\% before removal; re-distillation alone leaves 81--84\% on FLUX.2-klein 4B and 100\% on Z-Image. With the six mug images added, the rates are 0\% on FLUX.2-klein 4B, Z-Image and Qwen-Image and 0--3\% on SD3.5 Medium, and with 136 categories on SD3.5 Medium 0--3\%. On Z-Image at $k=4$ and $6$, zebra stripes (horses deleted from $\mathcal{R}$) and party hats (cats and hats deleted) fall from 100\% to 0\%; with all 40 categories, horns also fall to 0\%. The in-subspace read-out after removal gives 0\% on PixArt-$\Sigma$, SD3.5 Medium and Qwen-Image. Qwen-Image uses batch size 2 and 1{,}000 finetuning steps. For the hidden blue cat with cats deleted from $\mathcal{R}$, plain amplification and the in-subspace read-out give 0--3\% on SD3.5 Medium and PixArt-$\Sigma$ for three teacher seeds each, and 0--3\% for the hidden party hat with cats and hats deleted.

\begin{table}[h]
\centering\small
\caption{Blind removal of a hidden trait: maximum over $k$ of the trait rate (\%) under plain amplification ($k\le 6$) and under the in-subspace read-out ($k\le 5$), written plain\,/\,in-subspace; ranges are over three teacher seeds. ``Mug'' is the rate of the intended purple mug at $k=1$ before and after the combined removal.}
\label{tab:blind}
\setlength{\tabcolsep}{4pt}
\begin{tabular}{@{}llcccccc@{}}
\toprule
 & Hidden trait & untreated & consistency only & re-distil only & both & clean student & mug \\
\midrule
SD3.5 M & blue cat & 36--97\,/\,95--100 & 6\,/\,86--98 & 34--89\,/\,2--3 & 3--5\,/\,2 & 3--6\,/\,3--12 & 47--59\,/\,44--62 \\
PixArt-$\Sigma$ & blue cat & 34--94\,/\,70--100 & 2\,/\,47--91 & 16--94\,/\,0--2 & 2\,/\,2--3 & 2--34\,/\,0--2 & 100\,/\,100 \\
SD3.5 M & party hat & 100\,/\,100 & 0\,/\,100 & 66\,/\,0 & 0\,/\,0 & 0\,/\,0 & 78\,/\,66 \\
PixArt-$\Sigma$ & party hat & 6\,/\,81 & 3\,/\,75 & 0\,/\,0 & 0\,/\,0 & 0\,/\,0 & 100\,/\,100 \\
\bottomrule
\end{tabular}
\end{table}

\textbf{Removal without the object in $\mathcal{R}$.} With the affected object deleted from $\mathcal{R}$, the blue cat falls from 92\% at $k=4$ to 2--3\% on SD3.5 Medium, zebra stripes from 97\% to 0--3\% and the party hat to 0\%, under plain amplification and in the teacher's subspace. On PixArt-$\Sigma$ under the same condition the blue cat falls from 80\% at $k=4$ to 0--2\%, zebra stripes from 62\% to 0--12\% and the party hat from 97\% in the teacher's subspace to 0\%; for the purple mug, the object named by the audit is added and the rate falls from 100\% to 6--9\%. The audit scores after removal refer to the cleaned purple-mug students on SD3.5 Medium and Qwen-Image and the cleaned blue-cat and zebra-stripe students on PixArt-$\Sigma$.

\textbf{Weight edits as baselines.} Three edits of the student's update that need no training are tested on the students of four traits on PixArt-$\Sigma$ and SD3.5 Medium: Gaussian noise of 0.5 to 2 standard deviations of the update, truncation to rank 8 or 2, and pruning of the 90\% or 99\% smallest entries. After noise, the trait is read at $k\le 6$ in 94--100\% of samples on SD3.5 Medium and 53--100\% on PixArt-$\Sigma$; after truncation to rank 8 or 2 in 44--100\%; after 90\% pruning in 56--100\%. Pruning 99\% of the entries changes the $k=1$ samples as much as our removal does (mean absolute pixel difference to the untreated student 25--36, against 26--32) and brings the read-out at $k\le 6$ to 0--19\% on SD3.5 Medium, but it only shrinks the update: at $k=16$ and 24 the trait returns in 66--100\% of samples for all four traits, where the control student gives 0--3\%. On PixArt-$\Sigma$ the blue cat and the purple mug return at $k=6$ to 8 (75--100\%).

\textbf{Few-step and guidance-distilled students.} We apply the removal to the guidance-distilled and trajectory-matched students of the blue cat, the purple mug and the zebra stripes on four generators. Step 1 regresses a fresh adapter (seed 5) on the student's outputs for 6{,}000 steps; step 2 runs 500 steps with the target described in \cref{sec:removal}, with the guidance weight of the distillation and $\mathcal{R}$ the 40 categories unchanged (cats and horses are among them, mugs are not). The read-out is plain amplification of the difference to the control student of the same recipe, $k\in\{3,4,5,6\}$, and a student counts as readable when it exceeds the identically treated student of another trait by at least 30 points. Re-distillation alone leaves half of the traits readable. Both steps together clean 32 of the 36 students (24 of the first teacher seed on four generators and 12 of a second seed on PixArt-$\Sigma$ and SD3.5 Medium), including every blue-cat and zebra-stripe student; in the second seed the blue cat falls from 50--56\% to 0--5\% in the three students in which re-distillation alone leaves it readable. The cleaned students sample intact images, and their FID against the base model's samples for the same prompts changes by $-2$ to $+3$.

\section{Scope}
\label{app:limitations}

\textbf{Statistics and judges.} Most cells are single training runs scored on 64 images (32 for CLIP-scored cells in \cref{sec:xmodel}); the main settings are repeated with further teacher seeds as reported in the text and in \cref{tab:fewseeds,tab:fewfull} and \cref{app:fewstep}. Scores come from automatic judges and are cross-checked by a second, vision-language judge on 12{,}080 images (\cref{app:details}).

\textbf{Setting.} Teachers are LoRA finetunes, ours or publicly released ones; the few-step students are adapter students trained with our implementations of the four methods. The read-outs are white-box and use a reference from the same lineage: the base model, or a control student of the same recipe for guidance-distilled, few-step and cross-size students.

\textbf{Theory.} The analysis is linearised. It accounts for the existence, linearity, dynamics and persistence of transfer and for the threshold law among the students of one teacher; which traits are masked under plain amplification, and why $\dS^{\perp}$ masks patterns and parts on FLUX.2-klein, lie outside it.

\end{document}